\documentclass[10pt,a4paper]{article}
\usepackage{lamda-bbo}
\definecolor{themePurple}{HTML}{562695}
\definecolor{themePurpleBg}{HTML}{F5F1FB}
\usepackage{pifont}
\usepackage{multirow}
\definecolor{yesGreen}{HTML}{1E7E34}
\definecolor{noRed}{HTML}{C0392B}
\definecolor{partAmber}{HTML}{B9770E}
\newcommand{\cmark}{\textcolor{yesGreen}{\ding{51}}}
\newcommand{\xmark}{\textcolor{noRed}{\ding{55}}}
\newcommand{\pmark}{\textcolor{partAmber}{\ensuremath{\sim}}}

\newtcolorbox{takeawaybox}{
  colback=themePurpleBg,
  colframe=themePurple,
  boxrule=0pt,
  leftrule=2.5pt,
  arc=1.5pt,
  left=6pt, right=6pt, top=5pt, bottom=5pt,
  before skip=6pt, after skip=6pt
}
\newcommand{\pnrtakeaway}[1]{%
  \begin{takeawaybox}
    \textbf{\textcolor{themePurple}{Takeaway.}} #1
  \end{takeawaybox}
}

\tcbuselibrary{breakable}
\newtcolorbox{promptbox}[1]{
  breakable, title={#1},
  colframe=BBOHeading, colback=BBOTint, coltext=BBOInk,
  colbacktitle=BBOHeading, coltitle=white,
  fonttitle=\sffamily\bfseries\small, fontupper=\small\ttfamily,
  boxrule=.45pt, arc=4pt, boxsep=0pt,
  left=9pt, right=9pt, top=6pt, bottom=6pt, toptitle=4pt, bottomtitle=4pt,
  before skip=7pt, after skip=6pt,
  before upper={\raggedright\setlength{\parskip}{3pt}\setlength{\parindent}{0pt}}
}

\title{LLM Agents Can Beat Commercial EDA Tool from Scratch}
\author{%
    Ming Chen$^{1,2,\ddagger}$, Chengrui Gao$^{1,2,\ddagger}$, Rong-Xi Tan$^{1,2,\ddagger,\dagger}$, Peng Xie$^{1,2,\ddagger}$, Ruo-Tong Chen$^{1,2}$, Xi Lin$^{1,2}$, \\[2pt]
    Haoyuan Xu$^{1,2}$, Haopu Shang$^{1,2}$, Siyuan Xu$^{3}$, Mingxuan Yuan$^{3}$, Ke Xue$^{1,2,*}$, Chao Qian$^{1,2,*}$\\[7pt]
    {\normalfont\sffamily $^{1}$ State Key Laboratory of Novel Software Technology, Nanjing University, China}\\[2pt]
    {\normalfont\sffamily $^{2}$ School of Artificial Intelligence, Nanjing University, China}\\[2pt]
    {\normalfont\sffamily $^{3}$ Huawei Noah's Ark Lab}\\[4pt]
    {\normalfont\sffamily\small
    \textcolor[HTML]{562695}{$^{\ddagger}$} Equal Contribution
    \qquad
    \textcolor[HTML]{562695}{$^{\dagger}$} Technical Lead
    \qquad
    \textcolor[HTML]{562695}{$^{*}$} Corresponding Authors}
}

\BBOmarks{}
\BBOresources{%
  \BBOlink{\faGithub}{https://github.com/lamda-bbo/Agentic-EDA}{\texttt{https://github.com/lamda-bbo/Agentic-EDA}}}
\hypersetup{
  pdftitle={LLM Agents Can Beat Commercial EDA Tool from Scratch},
  pdfauthor={Ming Chen, Chengrui Gao, Rong-Xi Tan, Peng Xie, Ruo-Tong Chen, Xi Lin, Haoyuan Xu, Haopu Shang, Siyuan Xu, Mingxuan Yuan, Ke Xue, Chao Qian},
  pdfsubject={LLM agents for chip physical design},
  pdfkeywords={electronic design automation, physical design, LLM agents}}

\begin{document}
\maketitle
\begin{abstract}
Electronic Design Automation (EDA) turns billion-transistor semiconductor architectures into working silicon, with physical design serving as a critical backend stage that largely determines the final chip's power, performance, and area (PPA).
In practice, commercial EDA suites typically produce higher-quality layouts than open-source tools such as OpenROAD, and some AI-for-EDA approaches seek to narrow this gap by tuning flow parameters and optimizing scripts without changing the underlying placement and routing algorithms.
In this paper, we ask \textit{whether Large Language Model (LLM) agents can design and implement these algorithms from scratch without relying on existing placement or routing engines}. \textbf{To the best of our knowledge, we are the first to show that the resulting physical design tools can outperform both OpenROAD and a leading commercial flow}.
Our main experimental findings are as follows.
\mbox{\textbf{(1) Surpassing existing EDA tools.}} Guided solely by PPA and verification feedback, GPT-6.3-Astra develops separate physical design tools in C++ for seven RISC-V designs at both 45\,nm and 7\,nm, outperforming both OpenROAD and a leading commercial tool on all five PPA metrics with zero physical DRC and electrical DRV violations. Our tools meet setup timing on 12 of the 14 design--technology pairs, compared with 10 for the commercial flow.
\mbox{\textbf{(2) Cross-stage co-optimization.}} Building the EDA tool from scratch in a single codebase allows the agent to capture cross-stage coupling and jointly optimize placement and routing for each design.
\mbox{\textbf{(3) Recursive self-improvement and transfer.}} We evaluate the agent's capacity for Recursive Self-Improvement (RSI) across five public designs, where it continually refines a shared scaffold comprising the tool codebase and a playbook of engineering skills.
With this scaffold, the agent beats the commercial flow over PPA metrics with a $1.81\times$ speedup on an unseen design.
We also transfer the scaffold to five open-weight models that chip companies can deploy in-house.
All five adapt the EDA tool and produce DRC-free layouts for the unseen design.
\mbox{\textbf{(4) Open contest and 3D stacking.}} The agent can also develop a post-placement timing optimizer in eight hours, outperforming the ISPD 2026 human winner on all 12 benchmarks.
For face-to-face 3D chips, all eight layouts pass verification with a roughly 40\% smaller per-die footprint than the commercial 2D baseline.
Five match or improve upon that baseline in setup timing, power, and routed wirelength.
Together, these results show that LLM agents are closing the gap between academic and commercial EDA and opening a new path toward self-evolving development~of~\mbox{industry-level software}.
\end{abstract}

\section{Introduction}\label{sec:intro}
Large language model (LLM) agents have made rapid progress in software engineering~\citep{yang2024sweagent,huang2026deepswe} and algorithm design~\citep{romeraparedes2024funsearch,novikov2025alphaevolve} and are increasingly used to design and optimize complex engineering systems, including automobiles~\citep{openai2026mazda}, optical systems~\citep{sun2026lensdesigner}, and chips~\citep{openai2026chipdesign,anthropic2026electronics}.
These advances raise a natural question: \textit{Can an LLM agent autonomously engineer a production-grade industrial software system from scratch that outperforms mature commercial tools on challenging engineering problems?}

We study this question in Electronic Design Automation (EDA), the foundational software backbone of the modern semiconductor industry. As integrated circuits scale to billions of transistors, EDA tools are indispensable for turning architectural designs into working silicon, governing turnaround time, engineering cost, and chip performance~\citep{kahng2018reducing,huang2021ml4eda}. Within the design flow, physical design is a decisive backend stage that transforms a gate-level netlist into a manufacturable layout by placing standard cells and macros and routing millions of interconnections under timing and design-rule constraints~\citep{kahng2022vlsi}. Because physical geometry directly dictates interconnect delay, routing congestion, power consumption, and silicon footprint, physical design largely determines a chip's Power, Performance, and Area (PPA) and manufacturability~\citep{synopsys2024mlmp,cadence2025cerebrus}. 

\looseness=-1 The physical design flow involves a long sequence of stages, including floorplanning, placement, timing optimization, clock tree synthesis, routing, and engineering change orders~\citep{wang2009eda,kahng2022vlsi}. Each stage combines complex optimization problems with rigorous timing, power, and thermal simulation~\citep{pedram2006thermal,bhasker2009static,markov2015progress}. Moreover, these stages are tightly coupled, as upstream layout decisions strongly influence downstream routing congestion, parasitics, and timing, forming a unique long-horizon industrial optimization setting~\citep{kahng2018reducing}. Because of this complexity, industrial physical design relies heavily on commercial EDA suites built on decades of domain expertise. As a result, a clear gap in PPA and design-rule compliance remains between open-source tools such as OpenROAD~\citep{ajayi2019openroad} and commercial flows, motivating growing efforts to improve physical design with AI~\citep{huang2021ml4eda,zang2025dawn,ghose2026agentic}.

However, existing work on AI-for-EDA often targets individual design stages, such as GPU-accelerated analytical placement~\citep{lin2019dreamplace} and macro placement using reinforcement learning~\citep{mirhoseini2021graph,xue2024maskregulate} or diffusion models~\citep{lee2025chip}. More recent studies apply LLM agents to script generation, flow parameter tuning, and engineering change orders~\citep{ghose2025orfsagent,zang2025dawn,ghose2026agentic,li2026openlayout}, yet these approaches remain limited to the narrow decision space and options exposed by the underlying EDA tools. Going further, \citet{ghose2026audopeda} showed that an LLM agent can reduce routed wirelength by modifying the source code of OpenROAD's detailed placer, while still relying on its existing router to connect the cells. Nex-IC~\citep{nexagi2026nexic} similarly modifies OpenROAD's source code to accelerate the RTL-to-GDS flow. Because current open-source EDA tools still lag behind mature commercial suites in their core algorithms, methods built on top of them remain bounded by this underlying gap. Although \citet{gao2026reach} explored using LLM agents to rebuild an entire chip design flow, none of these studies has shown a clear advantage over commercial tools in end-to-end physical design.

\begin{figure}[t]
\centering
\includegraphics[width=\linewidth]{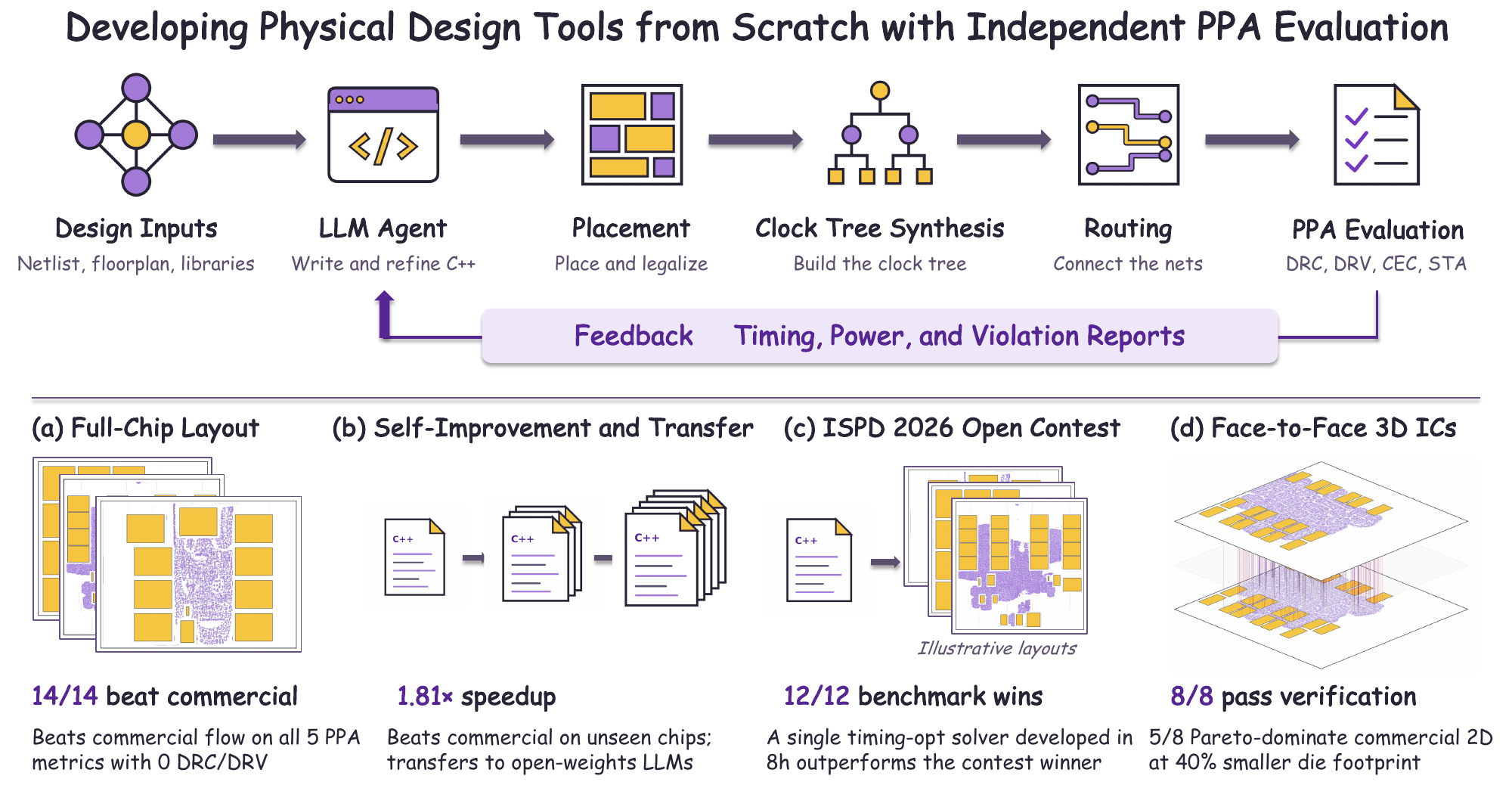}
\caption{An LLM agent builds a physical design tool from scratch and refines it using independent PPA evaluations and verification reports (top). Panels (a--d) summarize results on full-chip 2D physical design, self-improvement and transfer across designs and models, the ISPD 2026 buffering and sizing contest, and face-to-face 3D~IC~design,~respectively.}
\label{fig:overview}
\end{figure}

To the best of our knowledge, \textbf{we are the first to show that an autonomous LLM agent can develop a complete physical design tool from scratch that outperforms both OpenROAD and a leading commercial flow.}
We provide only the input design and standard programming tools, with no existing EDA engines, reference implementations, or human-written skills.
Under this setting, the agent equipped with GPT-6.3-Astra~\citep{openai2026gpt63astra} designs, implements, and executes physical design algorithms in C++ to generate candidate layouts, as shown in Figure~\ref{fig:overview}.
An independent evaluator uses commercial EDA tools to verify each layout and evaluate its PPA. The agent iteratively refines its algorithms using only the returned metrics and violation reports, similarly through an evolutionary learning process~\citep{zhou2019evolutionary}.
Starting from an empty workspace frees the agent from the constraints of existing tools and allows it to unify the full physical design flow, from floorplanning to routing and timing closure, in a single codebase for tight cross-stage co-optimization.

We conduct experiments on seven RISC-V designs from OpenROAD-flow-scripts \citep[ORFS;][]{ajayi2019openroad} at both 45\,nm and 7\,nm.
Experimental results show that the agent consistently outperforms both OpenROAD and the commercial flow.
Even after careful tuning, neither baseline matches the tools developed by the agent.
Our tools meet setup timing on 12 of the 14 design--technology pairs, compared with 10 for the commercial flow.
All 14 final layouts pass formal equivalence checking and have zero geometric and electrical design-rule violations.
By analyzing the development trajectories, we find that the agent effectively uses routing information to guide both placement and logic synthesis.
In our ablation study, we disable logic rewriting in both flows. Only the agent's tool meets the setup timing constraint on \texttt{swerv\_wrapper}.
We also evaluate how well the tools transfer among \texttt{ariane133}, \texttt{ariane136}, and \texttt{bp\_multi}.
With two hours of adaptation per transfer, the agent obtains feasible layouts in all six cases.

We further assess the agent's capacity for Recursive Self-Improvement (RSI) in chip physical design.
As GPT-6.3-Astra works through five public designs, it reuses and refines a scaffold comprising the tool codebase and a playbook of engineering skills.
After a brief period of adaptation, the tool achieves better PPA than the commercial flow on both held-out designs, \texttt{ariane136} and \texttt{swerv\_wrapper}.
Chip companies can deploy open-weight models on their own infrastructure to avoid sharing proprietary designs with external model providers.
We therefore test whether these models can reuse the scaffold that GPT-6.3-Astra develops on public designs.
DeepSeek-V4.1-Flash-1214~\citep{deepseek2026v41flash1214}, MiniMax-M4~\citep{minimax2026m4}, Kimi-K3.1-Pro~\citep{moonshot2026kimik31pro}, MiMo-V2.6-Pro~\citep{xiaomi2026mimov26pro}, and Hy4~\citep{tencent2026hy4} all obtain zero-DRC layouts for \texttt{ariane136} with this scaffold, whereas none succeeds from scratch.
We further investigate whether LLM agents can compete with human experts in an open design contest and tackle emerging challenges in chip physical design. Given eight hours, the agent develops a single timing optimizer that outperforms the ISPD 2026 human winner on all 12 cases~\citep{ispd2026contest}.
For an open challenge in chip physical design, face-to-face 3D integrated circuits~(ICs)~\citep{wang2027cu3d}, all eight layouts pass verification with a roughly 40\% smaller per-die footprint, and five Pareto dominate the commercial 2D baseline in setup timing, power, and routed wirelength.

Our main contributions are as follows.
\begin{itemize}
    \item We show that an LLM agent can develop full-chip physical design tools from scratch that outperform both open-source and commercial tools across seven designs.
    \item We find that the agent can perform RSI in chip physical design, transferring well to both unseen chips and agents equipped with open-weight models.
    \item We benchmark the agent on chip contest and opening problems, surpassing the winner of the ISPD 2026 contest and producing good, valid face-to-face 3D layouts under tight footprint constraints.
\end{itemize}

\section{Related Work}
\label{sec:related}

\paragraph{General-Purpose LLM Agents.}
LLM agents interleave reasoning with tool use~\citep{yao2023react,schick2023toolformer} and revise their strategies based on feedback from previous attempts~\citep{shinn2023reflexion}.
Writing and executing code allows agents to test and refine changes to existing software~\citep{wang2024codeact,yang2024sweagent}.
These capabilities also support end-to-end automation of AI research, from hypothesis generation to manuscript preparation~\citep{yamada2025aiscientistv2,lu2026automation,lange2026agenticscientist}.
Agents use performance feedback to guide algorithm discovery~\citep{romeraparedes2024funsearch,novikov2025alphaevolve}, with applications in fields such as operations research~\citep{ahmed2026agentic,zhang2027metasolvers} and machine learning~\citep{lyu2026fantasticml,du2026mlevolve}.
We study how an agent develops a full-chip physical design tool from scratch and refines it across designs using independent~PPA~evaluations.

\paragraph{Chip Physical Design Methods.}
In digital chip design, logic synthesis translates a hardware description into a gate-level netlist, while physical design transforms this netlist into a manufacturable layout~\citep{kahng2022vlsi}.
Two key stages of physical design are placement and routing. Placement determines the locations of circuit components, and routing determines the paths of the wires connecting them.
These decisions directly affect the performance and power consumption of the resulting chip.
A fundamental challenge lies in the coupling between placement and routing, as placing connected components closer together may increase local congestion and force wires to take longer paths.
Placement methods optimize the arrangement of large circuit blocks, known as macros~\citep{mirhoseini2021graph,shi2023wiremask,xue2024maskregulate,lee2025chip,gao2026explace}, and the distribution of standard cells~\citep{cheng2019replace,lin2019dreamplace}, followed by legalization and local refinement~\citep{pan2005efficient,spindler2008abacus}.
Routing is typically divided into global routing, which allocates limited routing resources among nets~\citep{pan2006fastroute}, and detailed routing, which determines the exact locations of wires and vias subject to design rules~\citep{kahng2021tritonroute}.
To account for the interaction between placement and routing, recent methods jointly optimize wirelength, timing, and routability during placement~\citep{lu2026c3po}.
In face-to-face 3D ICs, this coupling extends across dies, requiring coordinated placement on both dies~\citep{chen2024mixedsize,shi2025open3dbench} and routing-aware assignment of inter-die connections to available bonding sites~\citep{liu2024routingaware,wang2027cu3d}.

\paragraph{LLM Agents for Physical Design.} Research on LLM agents for physical design has progressed from operating existing EDA tools to developing the tools themselves~\citep{zang2025dawn,ghose2026agentic}.
Through scripting interfaces, agents can tune flow parameters~\citep{ghose2025orfsagent,coda2026a2orfo,li2026openlayout} and schedule optimization passes~\citep{ouyang2026retrieve}.
PCBRouteAgent~\citep{zhang2026pcbrouteagent} guides KiCad's router on printed circuit boards.
Agents can also perform localized modifications after routing to resolve timing violations in FPGAs~\citep{lin2026pact} and repair bonding defects in 3D ICs~\citep{ren2026agenticeco}.
Access to the underlying source code further enables agents to improve placement and timing repair algorithms, yielding reductions in routed wirelength and clock period~\citep{ghose2026audopeda}.
Nex-IC~\citep{nexagi2026nexic} reduces OpenROAD's runtime by improving memory access and parallelism.
Going further, agents have rebuilt an entire RTL-to-GDSII flow that rivals OpenROAD on small blocks but struggles to route larger designs~\citep{gao2026reach}.
As summarized in Table~\ref{tab:related_comparison}, however, existing work still relies on existing engines, isolated stages, open-source-only evaluation, or reference codebases.
We extend this line of research by developing full-chip physical design tools strictly from scratch, without external placement and routing~(P\&R) engines or reference implementations, and testing whether they can outperform leading commercial tools under independent PPA evaluation with~commercial~tools.

\begin{table}[htbp]
  \caption{LLM agents for physical design (PD). \cmark, \pmark, and \xmark\ denote full, partial, and no support, respectively. Full PD spans placement, CTS, and routing. Comm.\ Eval.\ denotes evaluation with commercial tools. Tool Code covers algorithm changes beyond scripting. From-Scratch Tool excludes reference implementations and external physical~design~engines.
  }
  \label{tab:related_comparison}
  \footnotesize\centering
  \setlength{\tabcolsep}{3.2pt}
  \renewcommand{\arraystretch}{1.12}
  \begin{tabularx}{\linewidth}{l X c c c c}
    \toprule
    \multirow{3}{*}[-2.1pt]{\textbf{Method}} &
    \multirow{3}{*}[-2.1pt]{\textbf{Focus / Scope}} &
    \multicolumn{2}{c}{\textbf{PD Scope}} & \multicolumn{2}{c}{\textbf{EDA Tool Dev.}} \\
    \cmidrule(lr){3-4}\cmidrule(lr){5-6}
    & & \makebox[3.1em]{\textbf{Full}} & \textbf{Comm.} & \makebox[3.1em]{\textbf{Tool}} & \textbf{From-Scratch} \\
    & & \textbf{PD} & \textbf{Eval.} & \textbf{Code} & \textbf{Tool} \\
    \midrule
    \multicolumn{6}{l}{\textit{\textbf{(i) Flow Orchestration \& Parameter Optimization}}} \\
    ChatEDA~\citep{wu2024chateda} & OpenROAD flow scripting \& DSE & \cmark & \xmark & \xmark & \xmark \\
    ORFS-agent~\citep{ghose2025orfsagent} & OpenROAD parameter tuning & \cmark & \xmark & \xmark & \xmark \\
    MCP4EDA~\citep{wang2025mcp4eda} & OpenLane backend-aware synthesis & \cmark & \xmark & \xmark & \xmark \\
    AgenticPD~\citep{ren2027agenticpd} & Stage-aware OpenROAD optimization & \cmark & \xmark & \xmark & \xmark \\
    OpenLayout~\citep{li2026openlayout} & Skill-guided commercial 28nm PD & \cmark & \cmark & \xmark & \xmark \\
    \midrule
    \multicolumn{6}{l}{\textit{\textbf{(ii) Layout Planning \& Physical Design Repair}}} \\
    RSR~\citep{ouyang2026retrieve} & Commercial post-route ECO & \xmark & \cmark & \xmark & \xmark \\
    AgenticECO~\citep{ren2026agenticeco} & TaiWei 3D post-route ECO & \xmark & \xmark & \pmark & \xmark \\
    MAGE~\citep{kahng2026mage} & Multimodal macro placement & \xmark & \cmark & \xmark & \xmark \\
    \midrule
    \multicolumn{6}{l}{\textit{\textbf{(iii) EDA Tool Modification \& Synthesis}}} \\
    EvoPlace~\citep{yao2026evoplace} & DREAMPlace GP algorithm evolution & \xmark & \xmark & \cmark & \xmark \\
    AuDoPEDA~\citep{ghose2026audopeda} & OpenROAD source-code evolution & \cmark & \xmark & \cmark & \xmark \\
    Nex-IC~\citep{nexagi2026nexic} & OpenROAD RTL-to-GDS acceleration & \cmark & \xmark & \cmark & \xmark \\
    MacroAgent~\citep{jiang2026macroagent} & Macro legalization algorithm synthesis & \xmark & \cmark & \cmark & \xmark \\
    \citet{gao2026reach} & Native Rust EDA toolchain rebuilding & \cmark & \xmark & \cmark & \pmark \\
    \midrule
    \rowcolor{BBOTint}
    \textbf{Ours} & \textbf{From-scratch 2D/3D PD tool} & \cmark & \cmark & \cmark & \cmark \\
    \bottomrule
  \end{tabularx}
\end{table}

\section{Developing EDA Tools for Physical Design with LLM Agents}
\label{sec:method}

In this section, we first formulate the chip physical design problem in Section~\ref{sec:method_problem} and then describe how an LLM agent develops a physical design tool from scratch in Section~\ref{sec:method_synth}.
In Section~\ref{sec:method_evo}, we further describe how we measure the recursive self-improvement ability of LLM agents in chip physical design and the transferability to open-weight models.

\subsection{Problem Formulation of Physical Design}
\label{sec:method_problem}

\textbf{Inputs and Outputs.}
Let $D$ denote a chip design specified by a gate-level Verilog netlist, an initial floorplan (DEF), technology and standard-cell libraries (LEF and Liberty), timing constraints (SDC), and power-grid specifications.
Given $D$, physical design produces a layout $L$, represented by a placed and routed layout file (\texttt{final.def}) and a post-route gate-level netlist (\texttt{final.v})~\citep{kahng2022vlsi}.
The layout specifies legal positions and orientations for all macros and standard cells, together with exact metal tracks and vias for all interconnections.

\textbf{Core Physical Design Stages.}
Transforming $D$ into $L$ spans several tightly coupled stages.
Floorplanning and placement arrange macros and distribute standard cells across the die to reduce wirelength and congestion, followed by legalization to align all cells to valid rows without overlaps.
Clock tree synthesis (CTS) builds a balanced clock network to deliver the clock signal to sequential elements with controlled skew and latency.
Global and detailed routing then allocate routing resources and determine exact wire segments and vias for every net.
Throughout and after these stages, timing optimization and engineering change orders (ECOs) refine both the netlist and the layout, such as through buffer insertion, gate sizing, and localized rerouting, to meet timing and electrical targets.

\textbf{Feasibility Constraints and Evaluation Metrics.}
Each submitted layout $L$ must satisfy strict functional, physical, and electrical constraints verified by commercial EDA tools.
First, because timing optimization can modify the netlist, the post-route netlist must pass combinational equivalence checking (CEC) to guarantee functional equivalence to the input netlist~\citep{mishchenko2006improvements}.
Second, the layout must implement all connections in the post-route netlist with zero physical design-rule checking (DRC) violations~\citep{kahng2021tritonroute}.
Third, the final layout must be free of electrical design-rule violations (DRVs), including those involving maximum capacitance (\texttt{max\_cap}) and maximum transition time (\texttt{max\_tran}) limits.
Subject to these hard constraints, we optimize the power, performance, and area (PPA) of the circuit~\citep{synopsys2024mlmp,cadence2025cerebrus}.
Specifically, after parasitic resistance and capacitance (RC) extraction and static timing analysis (STA), we evaluate performance using setup and hold worst negative slack (WNS) and total negative slack (TNS), power using total circuit power consumption, and physical efficiency using total cell area and routed wirelength (rWL).

\subsection{Agentic EDA Tool Development}
\label{sec:method_synth}

Figure~\ref{fig:overview} illustrates how an LLM agent develops a physical design tool from scratch for a given chip design $D$ within a wall-clock budget $T$.
We give the agent shell access to a network-isolated Linux container containing only the design files for $D$ and standard programming tools, with no existing physical design engines, reference implementations, or human-written skills.
Within the budget $T$, the agent autonomously and iteratively constructs and refines an EDA tool $S$ through three steps.

\begin{enumerate}
    \item \textbf{EDA tool construction.} The agent designs and implements an end-to-end EDA tool in C++ covering all the physical design stages, together with local layout checks, and determines \mbox{how these components interact}.\emergencystretch=2em
    \item \textbf{Layout generation.} At iteration $t$, the agent compiles and runs its current EDA tool $S_t$ on $D$, then submits the resulting layout (\texttt{final.def}) and post-route netlist (\texttt{final.v}), denoted jointly by $L_t$, to an independent evaluator $\mathcal{O}$.
    \item \textbf{Tool revision.} Using the diagnostic report $F_t$ returned by $\mathcal{O}$, the agent locates timing, power, or routing bottlenecks and revises its algorithms to produce $S_{t+1}$, repeating Steps~2 and~3 until the~budget~$T$~expires.
\end{enumerate}

\textbf{PPA Evaluation and Verification.}
At iteration $t$, the EDA tool and the independent evaluator $\mathcal{O}$ interact as follows.
\[
    L_t = S_t(D), \qquad F_t = \mathcal{O}(D, L_t).
\]
We run the commercial EDA tools outside the container so that the agent can inspect the diagnostic report $F_t$ without direct access to them.
As detailed in Section~\ref{sec:method_problem}, $\mathcal{O}$ verifies legality and functional equivalence and evaluates timing and power from extracted parasitics.
Following recent practices for evaluating frontier LLM agents~\citep{harbor2026framework,terminalbenchscience2026,zhu2026edgebench}, we report the best feasible layout submitted within the budget $T$\footnote{As we consider multiple PPA metrics, detailed settings for selecting the reported results are provided in Appendix~\ref{app:result-selection}.}.
We compare each layout against the commercial baseline on five PPA metrics, namely setup and hold WNS, total power, cell area, and routed wirelength.
\textbf{A layout $L$ earns the maximum reward $R(L) = 1$ if it has zero physical DRC violations, passes two independent combinational equivalence checks (Double CEC), and outperforms the commercial baseline on all five metrics.}

\subsection{Recursive Self-Improvement and Transferability to Open-Weight Models}
\label{sec:method_evo}

Once an LLM agent can develop a physical design tool for a given chip, a natural question is whether it needs to start from scratch for every new design.
Ideally, the agent could accumulate assets during the development process and reuse them on subsequent chip designs.
We thus study recursive self-improvement (RSI) in continual EDA tool development, where the agent accumulates and refines its scaffold across a sequence of chip designs~\citep{tan2026agent,asawa2026continuallearningbench,karten2026continualharnessonlineadaptation,li2026rsi}.
In this subsection, we formulate this setting and describe how we examine the agent's ability.

\paragraph{RSI in Continual EDA Tool Development.}
In practice, after finalizing a layout, chip designers usually move on to a new design.
However, similar placement and routing problems may arise across different designs.
We thus study whether the agent can use the experience gained on previous designs to achieve better PPA on subsequent ones within the same time budget.

Formally, let $D_1,\ldots,D_K$ denote a sequence of chip designs.
After working on $D_k$, the agent retains a \emph{scaffold} $M_k=(v_k,G_k)$.
Here, the tool codebase $v_k$ includes the physical design tool and the local verification routines the agent develops.
The agent records lessons from the evaluation reports as textual guidance $G_k$~\citep{shinn2023reflexion,zhang2026agenticcontextengineeringevolving,huang2026cascade}.

We give the agent a separate time budget of $T$ for each of the $K$ designs.
Let $\mathcal{A}_T(D,M)$ denote a run of the agent on design $D$ with initial scaffold $M$ under this budget.
Starting with an empty scaffold, the agent processes the designs sequentially according to
\[
    M_0=(\varnothing,\varnothing),\qquad
    (L_k^\star,M_k)=\mathcal{A}_T(D_k,M_{k-1}),\quad k=1,\ldots,K.
\]
Here, $L_k^\star$ denotes the best layout the agent obtains for $D_k$ within $T$.
The agent develops the tool from scratch only on $D_1$ and can revise both the code and the guidance on each subsequent design.

\paragraph{Measuring Self-Improvement.}
As the agent gains experience, we expect it to produce better initial layouts and adapt faster to a held-out design $D^\star\notin\{D_1,\ldots,D_K\}$.
We measure the initial DRC count and the time to the first submission that earns the maximum reward,
\[
    C_k(D^\star)=\operatorname{DRC}\bigl(L_k^0(D^\star)\bigr),\qquad
    \tau_k(D^\star)=\min\{t_{k,i}\mid t_{k,i}\leq B,\ R(L_{k,i})=1\}.
\]
Here, $L_k^0(D)$ denotes the layout produced by $v_k$ on $D$ without further LLM calls.
The agent adapts each $v_k$ independently to $D^\star$ with a separate budget $B$.
It submits its $i$-th layout $L_{k,i}$ at time $t_{k,i}$ measured from the start of adaptation.
We report initial timeouts separately and record a failure if no submission earns the maximum reward within $B$.

To test whether the agent suffers from catastrophic forgetting~\citep{shu2026agentclrigorousevaluationcontinual}, we rerun each $v_k$ on the first design $D_1$ without further LLM calls and record its runtime.
Since $v_1$ earns the maximum reward on $D_1$, we check whether later versions retain this ability using the indicator
\[
    \mathrm{Forget}_k(D_1)=\mathbb{I}\bigl\{R(L_k^0(D_1))<1\bigr\},\qquad k=2,\ldots,K.
\]

Ideally, both $C_k(D^\star)$ and $\tau_k(D^\star)$ decrease with $k$ while $\mathrm{Forget}_k(D_1)$ remains zero.

\paragraph{Transfer to Open-Weight Models.}
Adapting the tool to a new chip requires access to its netlist.
A chip company that cannot share proprietary netlists with an external model provider can run an open-weight model in-house.
We therefore study whether open-weight models can use the scaffold developed on public designs to adapt the tool to a new chip.

For this purpose, GPT-6.3-Astra condenses $G_K$ into a guide to the engineering skills it acquires on the public designs.
For each open-weight model, we first compare adapting the tool codebase $v_K$ alone with developing a tool from scratch.
To measure the additional benefit of the guidance, we then provide the same model with both $v_K$ and the guide.

\section{Experiments}
\label{sec:exp}

We first introduce the general experimental settings in Section~\ref{sec:exp_setup}.
In Section~\ref{sec:exp_2d}, we compare the 2D physical design tools that the agent develops from scratch with OpenROAD and a leading commercial flow.
In Section~\ref{sec:exp_gen}, we study how the agent improves its scaffold across chips and how open-weight models use it to adapt the tool to unseen designs.
Section~\ref{sec:exp_ablation} analyzes how the EDA tool evolves, the role of cross-stage co-optimization, and the effect of starting with OpenROAD.
Finally, in Section~\ref{sec:exp_3d}, we compare the agent with the ISPD 2026 contest winner and evaluate face-to-face 3D layouts under tight footprint constraints.

\subsection{General Experimental Settings}
\label{sec:exp_setup}

\paragraph{Default Agent and Sandbox Environment.}
Unless otherwise specified, all experiments run GPT-6.3-Astra~\citep{openai2026gpt63astra} with Codex agent harness~\citep{openai2025codex} and \texttt{reasoning\_effort=high} inside a network-isolated container allocated 4 CPUs and 16\,GiB of memory.
Task-specific compute, time budgets, and additional models are detailed in each subsection.
Full task prompts and container interaction protocols are provided in Appendix~\ref{app:prompts}, with an overview of prompts, budgets, and container resources~in~Appendix~\ref{app:prompts-map}.

\noindent
\begin{minipage}[t]{0.49\linewidth}
\vspace{0pt}
\paragraph{Benchmark Suite.}
Our core physical design studies use seven RISC-V processors from OpenROAD-flow-scripts~\citep[ORFS;][]{ajayi2019openroad}, each evaluated on a 45\,nm planar process (Nangate45) and a predictive 7\,nm FinFET process (ASAP7) to form 14 design--technology pairs.
As shown in Table~\ref{tab:benchmark_sizes}, the 14 input netlists contain 24{,}002 to 162{,}607 standard cells and 10 to 136 macros.
Each design has the same number of macros at both technology nodes.
All flows start from identical initial floorplans and Yosys-synthesized gate-level netlists from ORFS.
\end{minipage}\hfill
\begin{minipage}[t]{0.49\linewidth}
\vspace{0pt}
\captionsetup{type=table,position=above,skip=4pt}
\caption{Input sizes and clock periods (ns).}
\label{tab:benchmark_sizes}
\footnotesize
\setlength{\tabcolsep}{1.0pt}
\renewcommand{\arraystretch}{1.11}
\begin{tabular*}{\linewidth}{@{\extracolsep{\fill}}lcrrrrr@{}}
\toprule
\multirow{2}{*}{Design} & \multirow{2}{*}{$T_{\mathrm{clk}}$} & \multirow{2}{*}{Macros} & \multicolumn{2}{c}{45\,nm} & \multicolumn{2}{c@{}}{7\,nm} \\
\cmidrule(lr){4-5}\cmidrule(l){6-7}
 & & & Cells & Nets & Cells & Nets \\
\midrule
\texttt{bp\_fe} & 1.8 & 11 & 24,054 & 30,360 & 24,002 & 25,917 \\
\texttt{bp\_be} & 2.6 & 10 & 44,838 & 57,625 & 45,119 & 47,005 \\
\texttt{swerv\_wrapper} & 2.0 & 28 & 86,212 & 102,024 & 84,795 & 86,269 \\
\texttt{bp\_multi} & 0.8 & 26 & 89,462 & 112,265 & 84,333 & 86,753 \\
\texttt{black\_parrot} & 2.0 & 24 & 135,257 & 166,131 & 132,505 & 134,694 \\
\texttt{ariane133} & 4.0 & 133 & 156,447 & 194,681 & 162,607 & 164,952 \\
\texttt{ariane136} & 3.0 & 136 & 156,419 & 194,701 & 141,445 & 143,838 \\
\bottomrule
\end{tabular*}
\end{minipage}

We compare our tools against OpenROAD and a leading commercial physical design flow under the same PPA evaluation protocol at the nominal typical--typical (TT) corner.
Following \citet{shi2025open3dbench}, we evaluate all submissions using the feasibility checks and five PPA metrics defined in Section~\ref{sec:method_problem}.
A submission earns the maximum reward ($R=1$) if it achieves zero DRC violations, passes Double CEC, and Pareto dominates the commercial baseline across all five PPA metrics.

\subsection{Comparison with Open-Source and Commercial EDA Tools}
\label{sec:exp_2d}

We evaluate the agent on the same seven designs at 45\,nm and 7\,nm.
For each design--technology pair, the agent develops a separate physical design tool from scratch.

\paragraph{Setup.}
The time budget per design is 24\,h on the 45\,nm planar node (Nangate45) and 8\,h on the 7\,nm FinFET node (ASAP7).
We use the strongest uniform configuration for OpenROAD and enable high-effort settings for the commercial baseline.
After the synthesis budget expires, we run a separate DRV-closure stage without external EDA tools on the 14 final layouts to eliminate any remaining \texttt{max\_cap} or \texttt{max\_tran} violations.
Appendix~\ref{app:prompts-2d} provides the task prompts for both technology nodes and the~post-budget~\mbox{DRV-closure stage}.

\paragraph{Results.}
As shown in Table~\ref{tab:pnr_nodes}, the agent outperforms OpenROAD and the commercial flow on all five PPA metrics for each of the seven designs at both nodes.
All 14 layouts produced by the agent pass Double CEC with zero physical DRC violations and zero electrical DRVs.
The agent meets setup timing on 12 of the 14 pairs, compared with 10 for the commercial flow and one for OpenROAD.
Appendix~\ref{app:placements} shows the final placements from all three methods side by side.

At 45\,nm, only the agent meets setup timing on \texttt{black\_parrot} and \texttt{ariane136}.
At 7\,nm, the agent and the commercial flow meet setup timing on the same six designs, with the agent achieving lower power, smaller cell area, and shorter routed wirelength on all six.
The only design on which the agent misses setup timing is \texttt{bp\_multi}.
Compared with the commercial flow, the agent reduces the worst setup violation on this design from 690 to 254\,ps at 45\,nm and from 172 to 17\,ps at 7\,nm.

\pnrtakeaway{For each of the 14 design--technology pairs, the LLM agent with GPT-6.3-Astra builds a full-chip physical design tool from scratch that outperforms OpenROAD and the commercial flow on all five PPA metrics.}

\begin{table}[!t]
\centering
\caption{Comparison of OpenROAD, a leading commercial tool, and our agent-developed tools on full-chip physical design under the same PPA evaluation protocol. For each design and node, the agent develops an EDA tool from scratch. Cap and Tran count maximum capacitance and transition violations. \texttt{swerv} denotes \texttt{swerv\_wrapper}.}
\label{tab:pnr_nodes}
\normalsize
\setlength{\tabcolsep}{2.15pt}
\renewcommand{\arraystretch}{1.11}
\resizebox{\linewidth}{!}{%
\begin{tabular}{@{}>{\small}c>{\small}l@{\hspace{4.5pt}}|@{\hspace{4.5pt}}rrrrr>{\small}r@{\hspace{4.5pt}}|@{\hspace{4.5pt}}rrrrr>{\small}r@{}}
\toprule
\multirow{3}{*}[-2.5pt]{Design} &
\multicolumn{1}{c@{\hspace{4.5pt}}|@{\hspace{4.5pt}}}{\multirow{3}{*}[-2.5pt]{\small Method}} &
\multicolumn{6}{c@{\hspace{4.5pt}}|@{\hspace{4.5pt}}}{\textbf{Nangate45 (45\,nm)}} & \multicolumn{6}{c}{\textbf{ASAP7 (7\,nm)}} \\[\dimexpr\aboverulesep+\cmidrulewidth+\belowrulesep\relax]
\noalign{\vskip-\dimexpr\aboverulesep+\cmidrulewidth+\belowrulesep\relax}
\cmidrule(r{1em}){3-8}\cmidrule{9-14}
 & & Setup$\uparrow$ & Hold$\uparrow$ & Power$\downarrow$ & Area$\downarrow$ & rWL$\downarrow$ & Violations$\downarrow$ & Setup$\uparrow$ & Hold$\uparrow$ & Power$\downarrow$ & Area$\downarrow$ & rWL$\downarrow$ & Violations$\downarrow$ \\
 & & (ns) & (ns) & (mW) & ($\mu$m$^2$) & (mm) & DRC/Cap/Tran & (ns) & (ns) & (mW) & ($\mu$m$^2$) & (mm) & DRC/Cap/Tran \\
\midrule
 & OpenROAD & $-1.138$ & $-0.062$ & 129.37 & 211,032 & 1,738.1 & 0/144/768 & $+0.057$ & $+0.035$ & 27.88 & 16,237 & 458.6 & 1,720/0/31 \\
 & Commercial & $+0.015$ & $+0.079$ & 116.89 & 206,345 & 1,409.1 & 0/2/0 & $+0.007$ & $+0.022$ & 25.51 & 15,737 & 392.9 & 0/0/0 \\
\rowcolor{BBOTint}
\cellcolor{white}\multirow{-3}{*}{\texttt{bp\_fe}} & \textbf{Ours} & \textbf{$+0.143$} & \textbf{$+0.089$} & \textbf{113.99} & \textbf{204,718} & \textbf{1,406.0} & \textbf{0/0/0} & \textbf{$+0.816$} & \textbf{$+0.042$} & \textbf{23.87} & \textbf{15,471} & \textbf{359.5} & \textbf{0/0/0} \\
\midrule
 & OpenROAD & $-1.609$ & $+0.037$ & 136.05 & 250,914 & 3,155.3 & 0/166/66 & $-0.202$ & $-0.035$ & 22.32 & 17,549 & 716.7 & 2,909/0/73 \\
 & Commercial & $+0.002$ & $+0.051$ & 116.49 & 242,757 & 2,305.6 & 0/3/0 & $+0.003$ & $+0.022$ & 19.61 & 16,768 & 588.2 & 0/0/0 \\
\rowcolor{BBOTint}
\cellcolor{white}\multirow{-3}{*}{\texttt{bp\_be}} & \textbf{Ours} & \textbf{$+0.054$} & \textbf{$+0.064$} & \textbf{116.09} & \textbf{238,751} & \textbf{2,254.6} & \textbf{0/0/0} & \textbf{$+0.651$} & \textbf{$+0.030$} & \textbf{19.42} & \textbf{16,567} & \textbf{557.5} & \textbf{0/0/0} \\
\midrule
 & OpenROAD & $-0.793$ & $-0.140$ & 313.84 & 662,199 & 4,686.4 & 0/258/520 & $-0.022$ & $-0.026$ & 59.23 & 46,666 & 1,258.0 & 6,828/0/534 \\
 & Commercial & $+0.051$ & $+0.012$ & 267.31 & 641,905 & 3,119.2 & 0/4/0 & $+0.007$ & $0.000$ & 53.51 & 44,891 & 982.8 & 0/0/0 \\
\rowcolor{BBOTint}
\cellcolor{white}\multirow{-3}{*}{\texttt{swerv}} & \textbf{Ours} & \textbf{$+0.228$} & \textbf{$+0.051$} & \textbf{265.71} & \textbf{641,835} & \textbf{3,068.7} & \textbf{0/0/0} & \textbf{$+0.693$} & \textbf{$+0.034$} & \textbf{53.19} & \textbf{44,888} & \textbf{906.8} & \textbf{0/0/0} \\
\midrule
 & OpenROAD & $-12.499$ & $+0.041$ & 427.57 & 622,267 & 5,750.0 & 0/148/1,256 & $-0.170$ & $-0.016$ & 71.46 & 43,090 & 1,257.7 & 8,460/0/104 \\
 & Commercial & $-0.016$ & $+0.020$ & 361.77 & 597,535 & 3,636.6 & 0/26/0 & $+0.004$ & $+0.004$ & 62.48 & 41,546 & 1,044.8 & 0/0/0 \\
\rowcolor{BBOTint}
\cellcolor{white}\multirow{-3}{*}{\texttt{black\_parrot}} & \textbf{Ours} & \textbf{$+0.428$} & \textbf{$+0.079$} & \textbf{358.92} & \textbf{589,058} & \textbf{3,458.1} & \textbf{0/0/0} & \textbf{$+0.447$} & \textbf{$+0.032$} & \textbf{61.68} & \textbf{41,267} & \textbf{922.2} & \textbf{0/0/0} \\
\midrule
 & OpenROAD & $-2.323$ & $-0.533$ & 828.27 & 550,704 & 4,374.1 & 0/12/14 & $-0.910$ & $-0.468$ & 150.85 & 37,396 & 1,104.4 & 4,424/0/164 \\
 & Commercial & $-0.690$ & $+0.025$ & 743.15 & 543,057 & 3,025.3 & 0/0/0 & $-0.172$ & $0.000$ & 134.42 & 35,713 & 884.0 & 0/0/2 \\
\rowcolor{BBOTint}
\cellcolor{white}\multirow{-3}{*}{\texttt{bp\_multi}} & \textbf{Ours} & \textbf{$-0.254$} & \textbf{$+0.058$} & \textbf{741.14} & \textbf{535,729} & \textbf{3,020.0} & \textbf{0/0/0} & \textbf{$-0.017$} & \textbf{$+0.017$} & \textbf{134.05} & \textbf{35,634} & \textbf{808.6} & \textbf{0/0/0} \\
\midrule
 & OpenROAD & $-1.055$ & $-0.819$ & 237.84 & 756,225 & 6,822.7 & 0/409/17,969 & $-0.093$ & $-0.226$ & 122.71 & 41,429 & 1,581.1 & 10,862/100/16,270 \\
 & Commercial & $+0.207$ & $-0.033$ & 214.72 & 737,650 & 4,289.5 & 0/2/0 & $+0.076$ & $0.000$ & 117.99 & 37,892 & 1,135.8 & 0/0/1 \\
\rowcolor{BBOTint}
\cellcolor{white}\multirow{-3}{*}{\texttt{ariane133}} & \textbf{Ours} & \textbf{$+0.781$} & \textbf{$+0.021$} & \textbf{212.56} & \textbf{710,033} & \textbf{3,922.7} & \textbf{0/0/0} & \textbf{$+1.678$} & \textbf{$+0.037$} & \textbf{117.83} & \textbf{37,490} & \textbf{995.2} & \textbf{0/0/0} \\
\midrule
 & OpenROAD & $-2.085$ & $-0.032$ & 318.18 & 780,836 & 7,456.9 & 0/323/6,305 & $-0.381$ & $-0.061$ & 161.30 & 39,296 & 1,433.9 & 9,476/0/579 \\
 & Commercial & $-0.108$ & $-0.042$ & 280.51 & 748,011 & 4,337.7 & 0/8/0 & $+0.009$ & $0.000$ & 155.73 & 37,012 & 1,079.9 & 0/0/0 \\
\rowcolor{BBOTint}
\cellcolor{white}\multirow{-3}{*}{\texttt{ariane136}} & \textbf{Ours} & \textbf{$+0.789$} & \textbf{$+0.091$} & \textbf{272.94} & \textbf{717,189} & \textbf{4,012.7} & \textbf{0/0/0} & \textbf{$+1.241$} & \textbf{$+0.034$} & \textbf{155.53} & \textbf{36,557} & \textbf{1,016.2} & \textbf{0/0/0} \\
\bottomrule
\end{tabular}%
}
\end{table}

\subsection{Self-Improvement Across Chips and Transfer to Open-Weight Models}
\label{sec:exp_gen}

In Section~\ref{sec:exp_2d}, the agent develops a separate physical design tool from scratch for each design--technology pair.
We conduct three experiments to study how this work transfers across chips and models.
\begin{itemize}
    \item Pairwise cross-chip transfer: We examine whether adapting a tool from one chip to another yields better layouts than starting from scratch under the same time budget.
    \item RSI in continual EDA tool development: As the agent refines its scaffold across designs, we test whether it produces better initial layouts and adapts faster to held-out chips while retaining its performance on the first chip.
    \item Transfer to open-weight models: We evaluate whether open-weight models can reuse the codebase and engineering guide to place and route new chips.
\end{itemize}

\paragraph{Setup.}
All experiments use Nangate45 (45\,nm).
For pairwise transfer, we consider all six ordered pairs among \texttt{ariane133}, \texttt{ariane136}, and \texttt{bp\_multi}.
For each target chip, we compare the layouts obtained after 2\,h of adapting the source design's tool with those from the first 2\,h of the corresponding 24\,h~run~from~scratch.

For RSI in continual EDA tool development (Section~\ref{sec:method_evo}), the agent processes five public designs in the order \texttt{bp\_fe}, \texttt{bp\_be}, \texttt{black\_parrot}, \texttt{ariane133}, and \texttt{bp\_multi}.
On each design, the agent has $T=4$\,h to refine the tool codebase $v_k$ in C++ and update the textual guidance $G_k$ based on the evaluation reports.
We evaluate each scaffold $M_k=(v_k,G_k)$ on two held-out designs, \texttt{swerv\_wrapper} and \texttt{ariane136}.
For each design, we run $v_k$ without further LLM calls and, in a separate experiment, give the agent $B=4$\,h to adapt the tool starting from $M_k$.

To study how well the scaffold $M_5$ transfers to open-weight models that chip companies can deploy in-house to protect their proprietary designs, we evaluate five such models on the same two held-out designs.
We give each model 4\,h per design to adapt the tool using the accumulated scaffold $M_5$.
We use DeepSeek Harness~\citep[DSH;][]{deepseek2026harness} for DeepSeek-V4.1-Flash-1214~\citep{deepseek2026v41flash1214} and Claude Code~\citep{anthropic2025claudecode} for MiniMax-M4~\citep{minimax2026m4}, Kimi-K3.1-Pro~\citep{moonshot2026kimik31pro}, MiMo-V2.6-Pro~\citep{xiaomi2026mimov26pro}, and Hy4~\citep{tencent2026hy4}.
Appendix~\ref{app:prompts-gen} provides the prompts for all three transfer studies as well as the distilled engineering guide (\texttt{SKILL.md}, denoted \emph{Skill} in Table~\ref{tab:open_weight_transfer}).

\noindent
\begin{minipage}[t]{0.455\linewidth}\setlength{\emergencystretch}{1em}
\vspace{0pt}
\paragraph{Pairwise Cross-Chip Transfer.}
Differences between the source and target chip interfaces prevent the unmodified tools from producing a valid layout in any of the six cases.
After 2\,h of adaptation, all six layouts pass Double CEC with zero DRC violations.
The agent achieves better setup slack than when starting from scratch in five of the six cases and \mbox{reaches $R=1$ in three (Table~\ref{tab:pairwise_transfer})}.
\end{minipage}\hfill
\begin{minipage}[t]{0.49\linewidth}
\vspace{0pt}
\captionsetup{type=table,position=above,skip=4pt}
\caption{Change in best setup WNS (ps) after 2\,h of adaptation versus 2\,h from scratch. Shading marks runs in which the adapted tool reaches $R=1$.}
\label{tab:pairwise_transfer}
\small
\setlength{\tabcolsep}{3pt}
\setlength{\aboverulesep}{1.5pt}
\setlength{\belowrulesep}{2pt}
\begin{tabular*}{\linewidth}{@{\extracolsep{\fill}}lccc}
\toprule
\multirow{2}{*}[-1.9pt]{Target} & \multicolumn{3}{c}{Source design} \\
\cmidrule(lr){2-4}
 & \texttt{ariane133} & \texttt{ariane136} & \texttt{bp\_multi} \\
\midrule
\texttt{ariane133} & --- & \cellcolor{BBOAccent!13}$+265$ & \cellcolor{BBOAccent!13}$+25$ \\
\texttt{ariane136} & \cellcolor{BBOAccent!13}$+508$ & --- & $+272$ \\
\texttt{bp\_multi} & $+33$ & $-92$ & --- \\
\bottomrule
\end{tabular*}
\end{minipage}\par
\begin{figure}[!t]
\centering
\includegraphics[width=\linewidth]{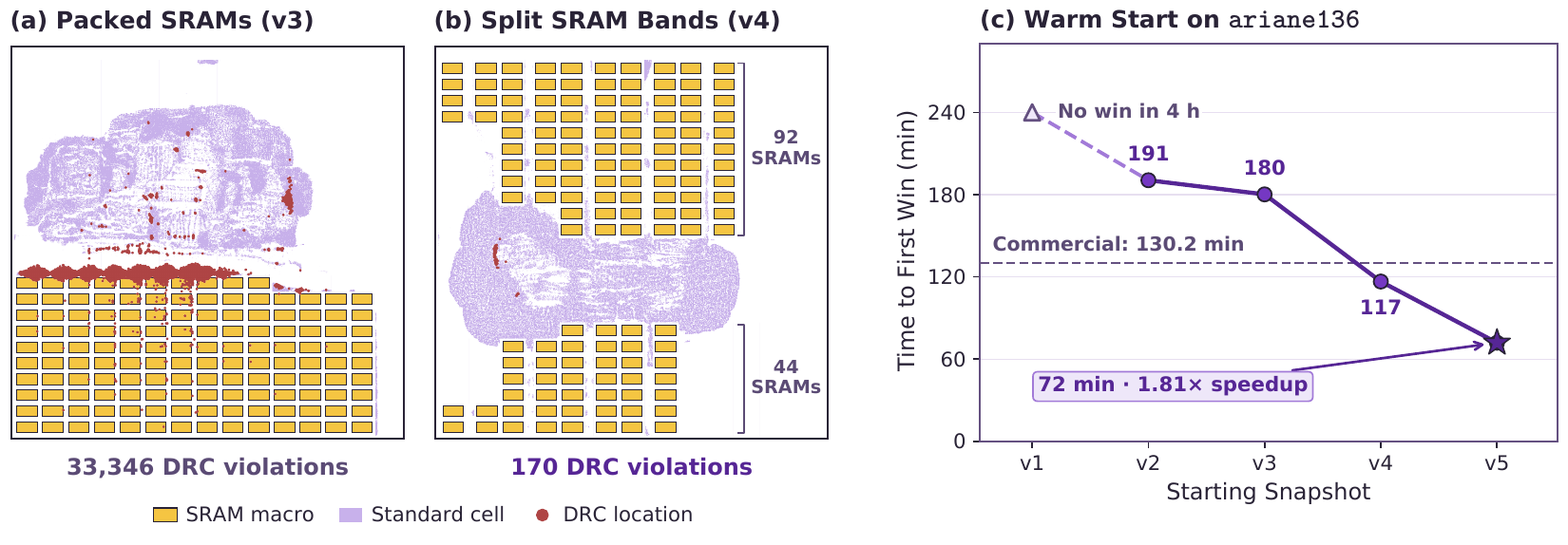}
\caption{Transfer to \texttt{ariane136}. \textbf{(a,b)} We run both versions of the tool without further LLM calls. While $v_3$ packs all 136 SRAMs along one edge, $v_4$ splits them into two bands using the routine developed on \texttt{ariane133}. \textbf{(c)} Time to first $R=1$ with 4\,h per scaffold $M_k=(v_k,G_k)$ (x-axis labeled by codebase snapshot $v_k$). The $1.81\times$ speedup over the commercial flow excludes prior development.}
\label{fig:rsi_speedup}
\end{figure}

\vspace{-5pt}
\paragraph{RSI in Continual EDA Tool Development.}
As shown in Table~\ref{tab:rsi}, the same update to the tool can have different effects on the two held-out designs.
After the agent works on \texttt{ariane133}, the initial DRC count $C_k$ on \texttt{ariane136} drops from 33,346 for $v_3$ to 170 for $v_4$ (Figure~\ref{fig:rsi_speedup}a--b), whereas it rises from 24,350 to 26,682 ($+9.6\%$) on~\texttt{swerv\_wrapper}.

The time needed to adapt the tool can decrease even when the initial DRC count stays the same.
For example, $v_4$ and $v_5$ both incur 170 DRC violations on \texttt{ariane136}, yet the agent reaches $R=1$ sooner with $M_5$ than with $M_4$.
As shown in Figure~\ref{fig:rsi_speedup}c, the adaptation time $\tau_k$ decreases monotonically from $k=2$ to $k=5$.
Across both held-out designs, warm-starting from $M_5$ reaches zero DRC faster than building a tool from scratch ($v_0$) and achieves $R=1$ within 4\,h, whereas $v_0$ fails to do so (Table~\ref{tab:rsi}, Panel~B).
Excluding the time spent on the five public designs, adapting from $M_5$ yields a $1.81\times$ speedup over the commercial flow on \texttt{ariane136}.

To check for catastrophic forgetting, we rerun each version of the tool on the first design, \texttt{bp\_fe}, without further LLM calls.
All five versions achieve $R=1$ and run about an order of magnitude faster than the commercial flow. Thus, $\mathrm{Forget}_k(D_1)=0$ for $k=2,\ldots,5$.

\begin{table}[!t]
\centering
\caption{Continual EDA tool development across five public 45\,nm designs ($v_1 \to v_5$). \emph{Panel~A} evaluates each frozen tool version without further LLM calls on two held-out designs (DRC count) and checks for regressions on the initial design \texttt{bp\_fe} (all versions retain 0\,DRC and $R{=}1$). \emph{Panel~B} compares starting from scratch ($v_0$) with a warm start from $M_5=(v_5,G_5)$ on the held-out designs. Fail means no submission reached $R{=}1$ within 4\,h (240\,min). Speedup ratios relative to commercial runtime $T_{\mathrm{comm}}$ exclude prior development.}
\label{tab:rsi}
\footnotesize
\setlength{\tabcolsep}{3.5pt}
\renewcommand{\arraystretch}{1.12}
\resizebox{\linewidth}{!}{%
\begin{tabular}{@{}cllrrccc@{}}
\toprule
\multirow{2}{*}[-1.9pt]{Ver.} & \multirow{2}{*}[-1.9pt]{Stage Design} & \multirow{2}{*}[-1.9pt]{Key Algorithmic Update} &
\multicolumn{2}{c}{\textbf{Codebase Size}} & \multicolumn{2}{c}{\textbf{Held-Out Designs}} & \multicolumn{1}{c}{\textbf{Seen ($D_1$)}} \\
\cmidrule(lr){4-5}\cmidrule(lr){6-7}\cmidrule(l){8-8}
 & & & Files & C++ LOC & \texttt{swerv\_wrapper} & \texttt{ariane136} & \texttt{bp\_fe} \\
\midrule
\rowcolor{BBOTint}
\multicolumn{8}{l}{\emph{Panel A. Frozen tool evaluation (no LLM calls)}} \\
$v_1$ & \texttt{bp\_fe} & Area-only density model & 55 & 5,016 & Timeout & 100,000 DRC & 0 DRC, $R{=}1$ (301.0\,s) \\
$v_2$ & \texttt{bp\_be} & Pin-density \& routing demand & 83 & 7,866 & 38,218 DRC & Timeout & 0 DRC, $R{=}1$ (194.0\,s) \\
$v_3$ & \texttt{black\_parrot} & Congestion-aware Poisson spreading & 102 & 9,999 & \textbf{24,350 DRC} & 33,346 DRC & 0 DRC, $R{=}1$ (\textbf{184.8\,s}) \\
$v_4$ & \texttt{ariane133} & Bus-driven SRAM macro banking & 125 & 11,817 & 26,682 DRC & \textbf{170 DRC} & 0 DRC, $R{=}1$ (193.0\,s) \\
$v_5$ & \texttt{bp\_multi} & Joint clock-skew scheduling & 135 & 12,610 & 26,682 DRC & \textbf{170 DRC} & 0 DRC, $R{=}1$ (195.2\,s) \\
\midrule
\rowcolor{BBOTint}
\multicolumn{8}{l}{\emph{Panel B. Held-out adaptation by GPT-6.3-Astra within 4\,h: From-Scratch ($v_0$) $\to$ Warm-Start from $M_5=(v_5,G_5)$}} \\
\multicolumn{5}{l}{First 0-DRC layout (min, $v_0 \to M_5$) $\downarrow$} & $74.5 \to \mathbf{52.8}$ & $73.6 \to \mathbf{71.9}$ & --- \\
\multicolumn{5}{l}{Time to first $R{=}1$ layout, $\tau$ (min, $v_0 \to M_5$) $\downarrow$} & $\text{Fail} \to \mathbf{154.4}$ & $\text{Fail} \to \mathbf{71.9}$ & --- \\
\multicolumn{5}{l}{Speedup vs.\ commercial flow ($T_{\mathrm{comm}}/\tau$, $v_0 \to M_5$) $\uparrow$} & $\text{Fail} \to \mathbf{0.65\times}$ & $\text{Fail} \to \mathbf{1.81\times}$ & --- \\
\midrule
\multicolumn{5}{l}{Reference: commercial flow runtime, $T_{\mathrm{comm}}$ (min)} & 100.5 & 130.2 & 44.0 \\
\bottomrule
\end{tabular}%
}
\end{table}

\paragraph{What Changes Across Designs ($v_1 \to v_5$).}
Two consistent behaviors appear across the five tool versions and their adaptation trajectories:

\begin{enumerate}[leftmargin=*,itemsep=4pt,parsep=3pt]
    \item \emph{Relaxing design-specific assumptions.}
When a new design violates an assumption in the tool, the agent goes beyond parameter tuning and revises the algorithm to cover a broader range of designs.
The placement algorithm for \texttt{bp\_fe} estimates placement density from cell area alone. On the denser designs \texttt{bp\_be} and \texttt{black\_parrot}, this estimate misses local routing congestion.
The agent therefore models pin crowding and directional routing demand in $v_2$ and adds global Poisson spreading and congestion-aware placement in $v_3$.
Similarly, the tight 0.8\,ns clock period of \texttt{bp\_multi} leads the agent to replace independent skew adjustments at individual endpoints with joint clock scheduling in $v_5$.

The SRAM placement algorithm in $v_4$ illustrates how such changes transfer across designs.
On \texttt{ariane133}, packing the 133 identical SRAM macros together causes severe routing congestion.
The agent therefore groups the macros into banks according to their bus connections and draws the associated logic toward the pin-facing edges of the macros.
The rule exploits the common structure of arrays of identical SRAMs and uses no constants specific to \texttt{ariane133}.
Applying it unchanged to the 136 SRAM macros on \texttt{ariane136} reduces the initial DRC count (Figure~\ref{fig:rsi_speedup}a--b).

    \item \emph{Reusing core algorithms during adaptation.}
On each held-out design, the agent leaves over 85\% of the core source files in the final tool codebase unchanged and directly reuses the core routines for clock scheduling, timing optimization, and post-legalization refinement.
Its edits focus on structural differences between chips.
For \texttt{ariane136}, which belongs to the same family as \texttt{ariane133}, the agent only needs to account for I/O ports along multiple die edges to achieve zero DRC violations and $R=1$ by the second submission.
The other design, \texttt{swerv\_wrapper}, belongs to a different processor family. Its mix of SRAM types makes the banking scheme for identical macros unsuitable.
The agent instead arranges the different SRAMs in strips, eliminating all DRC violations by the second submission.
To close the remaining PPA gap and reach $R=1$, it uses extracted resistances and capacitances to guide incremental gate sizing and calibrates timing estimates at selected endpoints.
\end{enumerate}

\begin{table}[!t]
\centering
\caption{Transfer to open-weight models. Five models each adapt $v_5$ for 4\,h per held-out design, with or without \emph{Skill}. Metrics are DRC count, setup WNS (ns), and total power (mW). The pooled score is $100W/22$, where $W$ denotes wins over 22 pairwise matchups among all 12 entries across both designs: when either layout has DRC violations, fewer violations counts as 1 win; when both are DRC-free, higher setup WNS and lower power each count as 0.5 wins.}
\label{tab:open_weight_transfer}
\includegraphics[width=\linewidth]{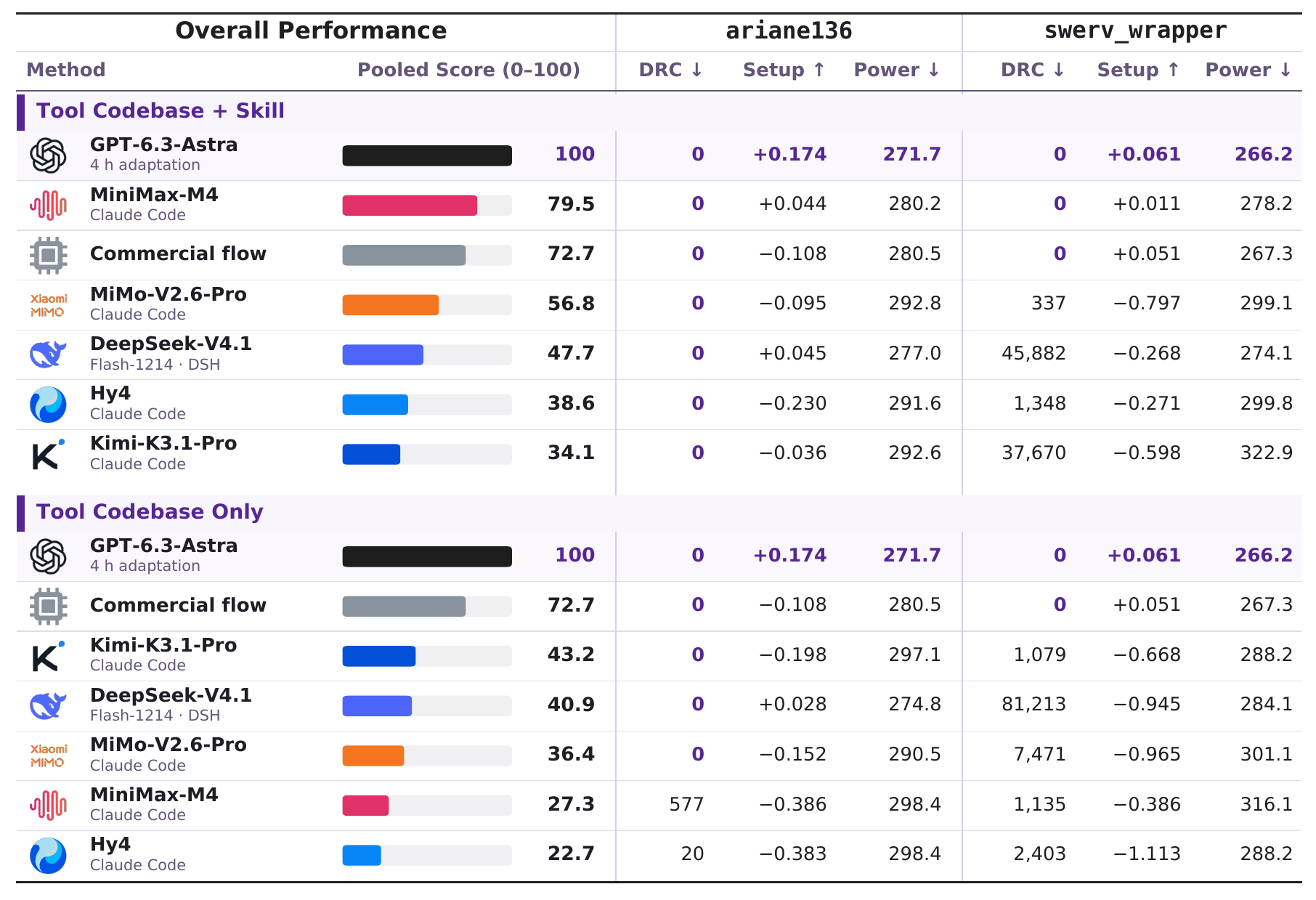}
\end{table}

\paragraph{Transfer to Open-Weight Models.}
Starting from scratch, none of the five open-weight models produces a legal, fully routed layout on either design within the allotted time, yielding no PPA measurements across the ten runs.
As shown in Table~\ref{tab:open_weight_transfer}, reusing the evolved tool codebase $v_5$ enables all five models to produce routed layouts eligible for PPA evaluation on both designs after 4\,h of adaptation.
On \texttt{ariane136}, for which the training set contains designs from the same family, three models achieve DRC-clean layouts with the tool codebase alone. Adding \emph{Skill} eliminates the remaining DRC violations for MiniMax-M4 and Hy4 and improves setup slack for all five models. Moreover, four models achieve better setup slack than the commercial flow.

Cross-family transfer to \texttt{swerv\_wrapper} is more challenging. Nevertheless, \emph{Skill} reduces DRC violations and improves setup slack for four of the five models. MiniMax-M4 achieves a DRC-clean layout and meets setup timing, while MiMo-V2.6-Pro reduces its DRC count by over 95\%. DeepSeek-V4.1-Flash-1214 and Hy4 also achieve substantial improvements in setup slack. Kimi-K3.1-Pro, however, exhibits an increase in both DRC violations and power consumption. These results highlight the transferability of the evolved tool codebase across models and the value of accumulated design knowledge, while revealing the limitations of knowledge transfer across design families.

\pnrtakeaway{Algorithms developed for one chip can shorten adaptation time on another. Reusing the codebase and distilled guide from public designs enables open-weight models to place and route unseen chips, clearing DRC on \texttt{ariane136} though remaining mixed on \texttt{swerv\_wrapper}.}

\subsection{Mechanisms Behind EDA Tool Evolution}
\label{sec:exp_ablation}

Section~\ref{sec:exp_2d} shows that building an EDA tool from an empty directory can outperform mature physical design tools.
Inspection of the seven 45\,nm workspaces confirms that the agent builds a C++ EDA tool for each design.
The median time from the start of a run to the first layout that passes commercial DRC is 48.2 minutes.
To understand these gains, we trace how the agent develops its EDA tool, examine its cross-stage co-optimization mechanisms, and compare its performance with that of the same agent starting from OpenROAD.

\begin{figure}[!t]
\centering
\includegraphics[width=\linewidth]{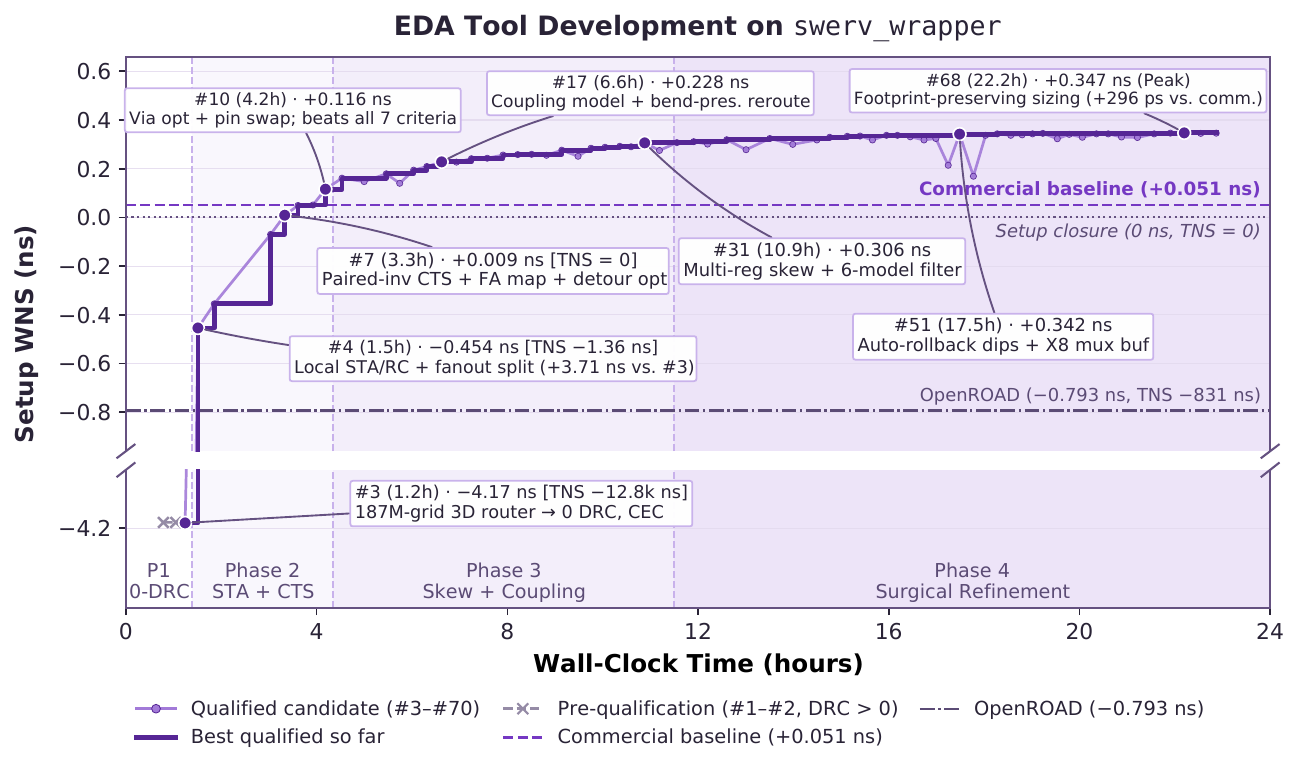}
\caption{Evolution of the agent-built EDA tool over 70 submissions (24\,h) on \texttt{swerv\_wrapper} at 45\,nm, tracked by setup WNS. The tool progresses through four phases: building a legal 0-DRC flow (Phase~1, \#1--\#3), adding local timing analysis and clock tree synthesis to pass OpenROAD and beat the commercial baseline on all five PPA metrics (Phase~2, \#4--\#10; ``7 criteria'' in the annotation denotes 0\,DRC, Double CEC, and the five PPA metrics), layering coupling-aware rerouting and useful-skew scheduling with timer calibration (Phase~3), and applying in-place gate sizing with rollback on regressions (Phase~4).}
\label{fig:swerv_traj}

\vspace{8pt}
\includegraphics[width=\linewidth]{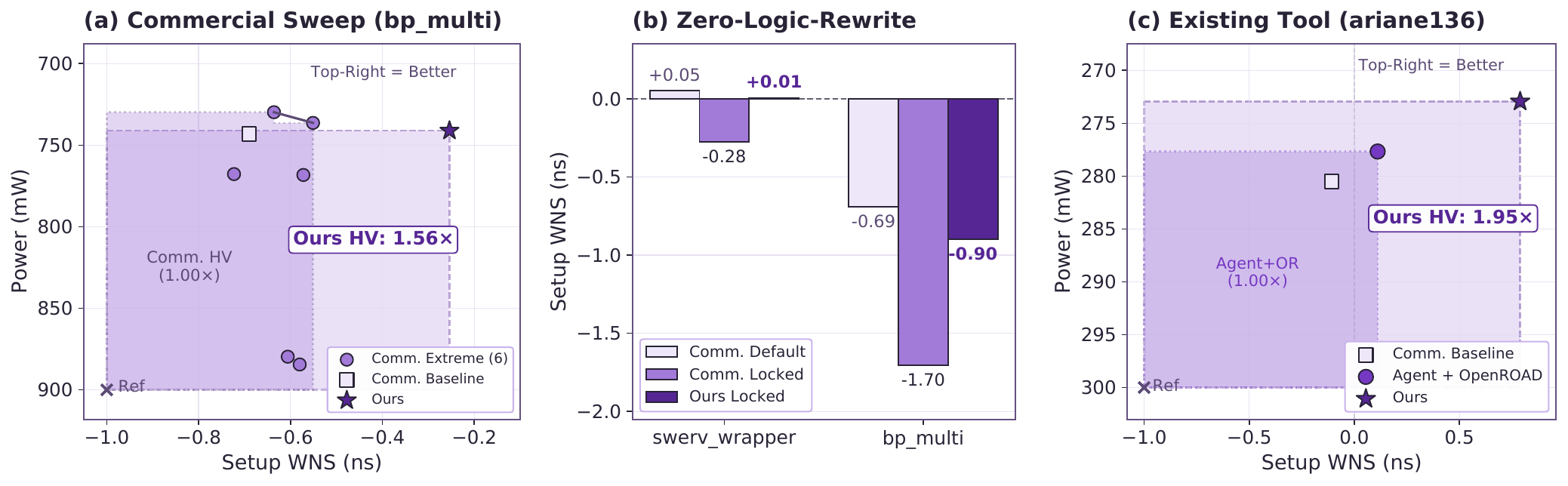}
\caption{Ablation studies at 45\,nm isolating the sources of our gains. (a) Baseline tuning: our single layout versus the Pareto front of seven commercial runs (one default baseline and six high-effort sweeps, labeled \emph{Comm.\ Extreme}) on \texttt{bp\_multi}. (b) Logic resynthesis: setup WNS when logic resynthesis is disabled in both flows (\emph{Locked}), shown alongside the default commercial flow (\emph{Comm.\ Default}). (c) Tool access: building from scratch versus working on OpenROAD (\texttt{Agent+OpenROAD}) on \texttt{ariane136}, with the commercial baseline shown for reference. Shading in (a) and (c) shows setup--power hypervolume (HV) relative to $(-1\,\mathrm{ns},900\,\mathrm{mW})$ and $(-1\,\mathrm{ns},300\,\mathrm{mW})$, respectively.}
\label{fig:rq2_ablations}
\end{figure}

\paragraph{Setup.}
All studies in this subsection are conducted at 45\,nm.
We trace the full 70-submission tool-development trajectory on \texttt{swerv\_wrapper} (Figure~\ref{fig:swerv_traj}), examine cross-stage co-optimization mechanisms across \texttt{ariane136}, \texttt{swerv\_wrapper}, and \texttt{bp\_multi}, and run three 8\,h controlled comparisons (Figure~\ref{fig:rq2_ablations}): (a) a 12-run high-effort commercial parameter sweep on \texttt{bp\_multi} and \texttt{ariane133}, (b) a symmetric logic-resynthesis lock on \texttt{swerv\_wrapper} and \texttt{bp\_multi}, and (c) an \texttt{Agent+OpenROAD} run on \texttt{ariane136} with full write access to OpenROAD's C++20 codebase, configured for incremental rebuilds.
Appendix~\ref{app:prompts-ablation} provides the prompts for the logic-resynthesis lock and the \texttt{Agent+OpenROAD} study.

\paragraph{How an EDA Tool Evolves from Scratch (\texttt{swerv\_wrapper}).}
Building from scratch lets the agent keep placement, routing, and timing in a single codebase rather than calling separate tools through scripts.
Figure~\ref{fig:swerv_traj} tracks setup WNS across 70 submissions on \texttt{swerv\_wrapper}:
(1) \emph{Legal layout first (Phase~1).} The agent starts with an end-to-end flow: an ePlace-style 2D global placer~\citep{lu2015eplace}, an Abacus-style legalizer~\citep{spindler2008abacus}, and a PathFinder-style 3D router~\citep{mcmurchie1995pathfinder} with pin-access reservation. It reaches 0 DRC by Submission~\#3 and stays DRC-free afterward.
(2) \emph{Clock tree and timing closure (Phase~2).} In the same codebase, the agent adds a local non-linear delay model (NLDM) static timing analyzer~\citep{bhasker2009static}, placement-aware logic resynthesis, and a low-power clock tree. It surpasses OpenROAD's setup WNS at Submission~\#4 ($-0.454$ vs.\ $-0.793$\,ns), meets setup timing by Submission~\#7 ($+0.009$\,ns), and reaches $R=1$ by Submission~\#10 ($+0.116$\,ns).
(3) \emph{Timer calibration and local tuning (Phases~3--4).} Since the evaluator only lists the 20 worst timing endpoints, the agent uses the cutoff slack as a lower bound to calibrate its local timer on unreported paths. It then adds coupling-aware rerouting, useful-skew optimization, in-place gate sizing, and rollback when an edit hurts timing or legality.

\paragraph{Cross-Stage Co-Optimization.}
In conventional physical design flows, synthesis, placement, and routing are exposed as opaque stages governed by fixed internal heuristics, making custom bidirectional feedback difficult.
Owning a single in-memory codebase allows downstream detailed physical measurements to directly guide upstream optimization:
\begin{itemize}
    \item \textbf{Routing-feedback placement (\texttt{ariane136}).} Rather than relying solely on coarse placement-stage congestion proxies, the EDA tool fits local via-density models from prior detailed routing runs and executes a second Poisson global placement pass to spread cells out of routing hotspots. On the same netlist, this trades a small increase in half-perimeter wirelength (HPWL) for substantially lower peak and high-percentile routing demand.
    \item \textbf{Physical-RC-aware logic resynthesis (\texttt{swerv\_wrapper}, \texttt{bp\_multi}).} Instead of rewriting logic without layout information, the tools evaluate candidate edits using estimated wire resistance and capacitance. On \texttt{swerv\_wrapper}, wire delay is included directly when restructuring critical logic chains via dynamic programming. On \texttt{bp\_multi}, capacitance changes caused by gate movement during post-route remapping are propagated back to upstream drivers, improving setup timing in a single pass.
\end{itemize}

\pnrtakeaway{The agent enables shift-left optimization by leveraging downstream physical design feedback, such as routing congestion and post-route parasitics, to guide the optimization of upstream algorithms.}

\paragraph{Ablation on Commercial Tuning and Logic Resynthesis.}
To check whether these gains come only from under-tuned baselines or netlist rewriting, we conduct two 45\,nm ablation studies (Figure~\ref{fig:rq2_ablations}a--b).
For these controlled runs, we directly compare the PPA metrics reported by the independent evaluator\footnote{The commercial control runs omit explicit \texttt{VDD}/\texttt{VSS} port declarations in their exported DEF files, so they bypass the automated PG-port check.}:
(1) \emph{Additional commercial tuning does not close the gap.} Across 12 high-effort runs on \texttt{bp\_multi} and \texttt{ariane133} (three optimization profiles evaluated on both the original and the agent-restructured netlists), none matches our tool across all five PPA metrics. On \texttt{bp\_multi}, our single solution achieves $1.56\times$ the setup--power hypervolume (measuring the region dominated in setup WNS and power; larger is better) of the Pareto front formed by all seven commercial runs (Figure~\ref{fig:rq2_ablations}a).

(2) \emph{Gains remain without logic resynthesis.} When logic resynthesis is disabled in both flows (keeping all non-buffer and non-inverter logic gates fixed on \texttt{swerv\_wrapper} and \texttt{bp\_multi}), every run achieves 0 DRC and passes Double CEC. Our tool still achieves better setup WNS on both designs, is the only locked flow to meet setup timing on \texttt{swerv\_wrapper}, and reduces total power on \texttt{bp\_multi} (Figure~\ref{fig:rq2_ablations}b).

\paragraph{Why Starting from an Existing Engine Falls Short (\texttt{Agent+OpenROAD}).}
On \texttt{ariane136} (Figure~\ref{fig:rq2_ablations}c), our from-scratch EDA tool achieves $1.95\times$ the setup--power hypervolume of \texttt{Agent+OpenROAD}, improving setup WNS by 678\,ps and reducing total power by 4.7\,mW.
Comparing the two development trajectories reveals three practical bottlenecks:
(1) \emph{Reluctance to modify a large legacy codebase.} Although the agent inspected OpenROAD's C++ source files (for placement and detailed routing), it never modified or rebuilt the core engine. Instead, it only edited Tcl scripts and fell far behind our from-scratch tool.
(2) \emph{Slow turnaround per iteration.} Invoking a large external binary via scripts makes each iteration slow (over 30\,min per full-chip detailed routing run, permitting only 11 PPA evaluations), whereas our compact C++ EDA tool performs incremental rip-up and reroute of timing-critical nets in seconds and completes 42 PPA evaluations.
(3) \emph{Direct control over core algorithms.} With a compact codebase of its own, the agent can revise core optimization algorithms rather than only tuning flow options. On \texttt{ariane136}, for example, it feeds via-density measurements from completed detailed routing runs into a second global placement pass to relieve congestion, and places the 16 groups of data-cache SRAMs sharing write-data lines facing common routing channels (Appendix~\ref{app:placements}).

This observation is consistent with recent results in black-box optimization~\citep{chen2027closer}, software engineering~\citep{xu2026devil,fan2026empirical}, and information retrieval~\citep{du2026infomosaic}, where agents sometimes perform worse with specialized tools than with general-purpose tools alone.

\pnrtakeaway{An LLM agent can obtain better layouts by developing its own physical design tool from scratch than by building on an existing one.}

\subsection{Competing with Human Experts and Tackling Open Challenges}
\label{sec:exp_3d}

In the previous sections, we compare the physical design tools developed by the agent with OpenROAD and a leading commercial flow.
We further investigate whether the agent can compete with human experts in algorithm design and tackle emerging challenges in chip physical design.

The ISPD 2026 contest on post-placement buffering and sizing allows us to compare the agent's optimizer with the winning entry on the same benchmarks under a common scoring protocol.
We also consider face-to-face 3D integration, where two dies are stacked to reduce the footprint of a chip.
Since only a limited number of bonding sites are available to connect the two dies, the agent needs to take routability into account when deciding how to partition the circuit between them.

\paragraph{Setup.}
For \emph{ISPD 2026 post-placement buffering and sizing}~\citep{ispd2026contest}, the benchmark suite includes eight public designs (14{,}635 to 1{,}378{,}521 placed components and 14{,}306 to 1{,}257{,}854 nets across two variants each of \texttt{aes\_cipher\_top}, \texttt{jpeg\_encoder}, \texttt{ariane}, and \texttt{bsg\_chip}) and four hidden designs (up to 1.545 million cells).
Given an 8\,h budget in a 16-CPU, 64\,GiB container with access only to the eight public designs, GPT-6.3-Astra develops a single timing optimizer (\texttt{run.sh}) that is evaluated unchanged across all 12 benchmarks under the official scoring protocol against the OpenROAD RSZ baseline and the human winner's published scores.
For \emph{face-to-face 3D IC design}, we use a 17-layer ASAP7 stack adapted from CU-3D~\citep{wang2027cu3d} (TT corner, 8\,h per layout, approximately 40\% smaller per-die footprint than commercial 2D baselines) across five designs (input components/macros: \texttt{riscv32i} 8.0K/4, \texttt{aes\_cipher\_top} 14.0K/0, \texttt{jpeg\_encoder} 43.2K/0, \texttt{swerv\_wrapper} 85.5K/28, and \texttt{ariane} 119.8K/37).
We evaluate two settings. In the \emph{tool-assisted} setting (all five designs), the agent can invoke commercial physical design tools to adapt existing flows to 3D design rules and starts without a pre-built power grid. In the \emph{from-scratch} setting (the three smaller designs), it develops a standalone 3D tool without external EDA tools, starting from an input DEF with the power grid and hybrid-bond power stacks pre-populated.
Appendix~\ref{app:prompts-3d} provides the ISPD~2026 contest prompt and the interaction protocols for both 3D design settings.

\paragraph{Beat Human Winners on ISPD 2026 Contest.}
Table~\ref{tab:ispd26} reports the official evaluation results across all 12 benchmarks.
(1) \emph{Winning on every benchmark.} The single optimizer developed on the eight public designs passes all 12 test cases and beats both the baseline and the human winner on every design, raising the overall weighted score from 1,438.06 to 1,558.95 ($+120.89$).
(2) \emph{Generalization to unseen designs.} More than half of the total margin over the human winner ($+62.61$ of $+120.89$, or 51.8\%) comes from the four hidden benchmarks, including the 1.5M-cell \texttt{bsg\_chip} designs, showing that the gains carry over beyond the public designs seen during development.

\begin{table}[htbp]
\centering
\caption{ISPD 2026 contest evaluation. The same buffering and sizing tool runs on all eight public and four hidden benchmarks. Totals are weighted according to the contest rules and computed from unrounded per-design scores.}
\label{tab:ispd26}
\footnotesize
\setlength{\tabcolsep}{4pt}
\resizebox{0.90\linewidth}{!}{%
\begin{tabular}{lrr>{\columncolor{BBOTint}}rr}
\toprule
ISPD 2026 Benchmark & Baseline & Human Winner & \textbf{GPT-6.3-Astra} & $\Delta$ vs.\ Winner \\
\midrule
Public total (8, weighted) & 742.58 & 1,019.09 & \textbf{1,077.36} & $+58.27$ \\
\midrule
\texttt{ariane\_h1} (hidden) & 67.97 & 75.08 & \textbf{86.16} & $+11.08$ \\
\texttt{ariane\_h2} (hidden) & 54.30 & 73.45 & \textbf{92.08} & $+18.63$ \\
\texttt{bsg\_chip\_h1} (hidden, 1.5M) & 68.34 & 77.62 & \textbf{85.19} & $+7.57$ \\
\texttt{bsg\_chip\_h2} (hidden, 1.5M) & 77.15 & 82.86 & \textbf{93.28} & $+10.42$ \\
\textbf{Hidden total (4, weighted)} & 364.97 & 418.97 & \textbf{481.58} & \textbf{$+62.61$} \\
\midrule
\textbf{Overall total (12, weighted)} & 1,107.55 & 1,438.06 & \textbf{1,558.95} & \textbf{$+120.89$} \\
\bottomrule
\end{tabular}%
}
\end{table}

\paragraph{Face-to-Face 3D stacking.}
Table~\ref{tab:3dic} highlights three findings:
(1) \emph{Passing all 3D checks.} We extend the verification and PPA evaluation protocol in Section~\ref{sec:method_synth} to cover passive hybrid bonding (Appendix~\ref{app:prompts-3d}). All eight layouts pass all 14 checks, including DRC, signal and power-grid connectivity, per-die isolation, and Double CEC.
(2) \emph{PPA gains over commercial 2D results.} Five of the eight layouts (four of five tool-assisted and one of three from-scratch) match or improve upon the commercial 2D baseline in setup timing, power, and routed wirelength while maintaining nonnegative hold slack and a roughly 40\% smaller per-die footprint (total silicon area across the two stacked dies is about 20\% larger than 2D). On \texttt{swerv\_wrapper} (tool-assisted), the agent places all SRAM macros on the top die above standard cells on the bottom die (Memory-on-Logic partitioning), producing the only timing-closed 3D layout with lower power and shorter wirelength. On \texttt{aes\_cipher\_top}, both 3D settings cut power and wirelength while improving setup slack.
\looseness=-1
(3) \emph{Limitations in 3D physical design.} Seven of the eight 3D layouts still fail to meet setup timing, and on \texttt{ariane}, the tool-assisted layout lags behind the 2D baseline in both setup slack and power. Moreover, on the three designs evaluated under both settings, the from-scratch setting does not outperform the tool-assisted one, yielding higher power on all three and worse setup slack on two. These results suggest that current LLMs are not yet strong enough for face-to-face 3D physical design on their own and still tend to rely on existing EDA tools, leaving clear room for future work on 3D physical design.

\pnrtakeaway{The agent can implement face-to-face 3D physical design flows from scratch, raising integration density and achieving better PPA than the 2D baseline on several designs. However, timing closure in 3D remains challenging, leaving clear room for future improvement.}

\begin{table}[t]
\centering
\caption{Comparison of commercial 2D and our face-to-face 3D layouts at the same target clock period $T_{\mathrm{clk}}$ (ns), where $M$ denotes the number of macros. All eight 3D layouts pass all 14 verification checks with 39.4--40.0\% smaller per-die area. \texttt{swerv} denotes \texttt{swerv\_wrapper}.}
\label{tab:3dic}
\small
\setlength{\tabcolsep}{6pt}
\renewcommand{\arraystretch}{1.12}
\begin{tabularx}{\linewidth}{@{}c >{\raggedright\arraybackslash}X|rrrrr@{}}
\toprule
\multirow{2}{*}[-2pt]{Design ($T_{\mathrm{clk}}$, $M$)} &
\multicolumn{1}{c|}{\multirow{2}{*}[-2pt]{Method}} &
Setup$\uparrow$ & Hold$\uparrow$ & Power$\downarrow$ & Per-Die Area$\downarrow$ & rWL$\downarrow$ \\
 & & (ns) & (ns) & (mW) & ($\mu$m$^2$) & (mm) \\
\midrule
 & Commercial 2D & $-0.207$ & $+0.032$ & 52.41 & 3,291 & 68.21 \\
\rowcolor{BBOTint}
\cellcolor{white} & \textbf{Ours (Tool-Assisted)} & $-0.174$ & $+0.030$ & \textbf{25.63} & \textbf{1,994} & \textbf{37.05} \\
\rowcolor{BBOTint}
\cellcolor{white}\multirow{-3}{*}{\texttt{aes\_cipher\_top} (0.25, 0)} & \textbf{Ours (From-Scratch)} & \textbf{$-0.127$} & \textbf{$+0.036$} & 46.40 & \textbf{1,994} & 37.70 \\
\midrule
 & Commercial 2D & $-0.176$ & $+0.021$ & 21.47 & 4,230 & 43.70 \\
\rowcolor{BBOTint}
\cellcolor{white} & \textbf{Ours (Tool-Assisted)} & \textbf{$-0.040$} & $+0.035$ & \textbf{16.95} & \textbf{2,560} & \textbf{29.69} \\
\rowcolor{BBOTint}
\cellcolor{white}\multirow{-3}{*}{\texttt{riscv32i} (0.95, 4)} & \textbf{Ours (From-Scratch)} & $-0.210$ & \textbf{$+0.036$} & 17.00 & \textbf{2,560} & 34.64 \\
\midrule
 & Commercial 2D & $-0.064$ & $+0.002$ & 121.14 & 6,857 & 93.65 \\
\rowcolor{BBOTint}
\cellcolor{white} & \textbf{Ours (Tool-Assisted)} & \textbf{$-0.062$} & $+0.003$ & \textbf{105.37} & \textbf{4,145} & 93.33 \\
\rowcolor{BBOTint}
\cellcolor{white}\multirow{-3}{*}{\texttt{jpeg\_encoder} (0.35, 0)} & \textbf{Ours (From-Scratch)} & $-0.073$ & \textbf{$+0.008$} & 122.50 & \textbf{4,145} & \textbf{85.52} \\
\midrule
 & Commercial 2D & $-0.567$ & $-0.112$ & 73.89 & 88,209 & 1,065.92 \\
\rowcolor{BBOTint}
\cellcolor{white}\multirow{-2}{*}{\texttt{swerv} (1.60, 28)} & \textbf{Ours (Tool-Assisted)} & \textbf{$+0.008$} & \textbf{$+0.004$} & \textbf{68.17} & \textbf{52,909} & \textbf{884.80} \\
\midrule
 & Commercial 2D & \textbf{$-1.175$} & $-0.024$ & \textbf{237.76} & 119,218 & 1,257.70 \\
\rowcolor{BBOTint}
\cellcolor{white}\multirow{-2}{*}{\texttt{ariane} (0.90, 37)} & \textbf{Ours (Tool-Assisted)} & $-1.296$ & \textbf{$-0.004$} & 246.44 & \textbf{71,647} & \textbf{787.90} \\
\bottomrule
\end{tabularx}
\end{table}

\section{Conclusion}
\label{sec:conclusion}

In this paper, we show that an LLM agent can develop full-chip physical design tools from scratch using independent PPA evaluations and verification reports.
On all 14 design--technology pairs, the tools developed by GPT-6.3-Astra outperform both OpenROAD and a leading commercial flow on all five PPA metrics.
Building the entire tool from scratch enables cross-stage co-optimization, yielding better results than those obtained with EDA tools.

The agent need not start from scratch for every new chip.
Across five public designs, it continually refines a shared scaffold comprising the tool codebase and a playbook of engineering skills.
With this scaffold, the agent outperforms the commercial flow on both held-out designs, \texttt{swerv\_wrapper} and \texttt{ariane136}, and achieves a $1.81\times$ speedup on the latter.
This scaffold can also be transferred to open-weight models.
All five models we evaluate obtain DRC-free layouts on \texttt{ariane136}, whereas none succeeds from scratch.

We further demonstrate the agent's ability to compete with human experts and tackle open challenges in chip physical design.
In eight hours, the agent develops a single timing optimizer that outperforms the ISPD 2026 human winner on all 12 benchmarks.
For face-to-face 3D ICs, all eight layouts pass verification with a roughly 40\% smaller per-die footprint than the commercial 2D baseline.
Five match or improve upon that baseline in setup timing, power, and routed wirelength.

Our findings highlight the potential of LLM agents to automate the development and continual improvement of EDA tools.
By exploiting the characteristics of individual chips and accumulating experience across designs, an agent can gradually develop more general and competitive optimization algorithms.
More broadly, we envision that this paradigm can extend to other engineering domains, enabling LLM agents to autonomously develop industrial software that outperforms mature commercial tools.

\paragraph{Future Work.}
\hyphenation{SinapisAI}
Based on our experimental results and analyses, we discuss several challenges and promising directions for future research.
\begin{enumerate}[leftmargin=*,itemsep=4pt,parsep=0pt]
    \item \textbf{An Open Benchmark for Chip Design Agents.}
    In Section~\ref{sec:exp_3d}, all eight layouts on the 3D stack adapted from CU-3D~\citep{wang2027cu3d} pass verification, yet only one meets its timing constraints.
    This motivates a broader evaluation of whether agents can meet stringent PPA targets while satisfying all design constraints on complex industrial chips.
    Recent benchmarks assess how well agents use existing EDA tools~\citep{liu2026posteda,li2026pdagentbench,li2026openlayout,buildachipbench2026}. We propose to compare the tools agents develop from scratch under the same compute budget.
    Evaluating successive versions of each tool on held-out designs would further reveal how well the agent generalizes across chips as it gains experience.
    We are working on a standard benchmark for chip design agents.

    \item \textbf{Improving Open-Weight Models for Chip Placement.}
    Our experiments in Section~\ref{sec:exp_gen} show that all five open-weight models fail to produce feasible layouts from scratch.
    However, given the tool codebase and engineering skills accumulated by GPT-6.3-Astra, they can successfully place and route a previously unseen chip, with four even outperforming the commercial flow in setup timing.
    This suggests that open-weight models may possess the requisite capabilities but have yet to internalize the relevant engineering knowledge.
    A promising direction is thus to synthesize diverse training environments for full-chip physical design~\citep{pi2026data,cheng2026terminalworld,shen2026seta} and collect successful trajectories for supervised fine-tuning, followed by long-horizon reinforcement learning with PPA and verification feedback~\citep{yang2026terminalrsi,liu2026outcomesstepsreliablesuccessaware,lu2026pcpo,wang2026qwengyre}.

    \item \textbf{Continual Improvement of EDA Agents.}
    The continual development experiments in Section~\ref{sec:exp_gen} reveal that algorithms developed on previous chips may generalize differently across chip architectures. Recent studies offer a possible explanation: successfully optimizing a quantitative metric does not necessarily imply an understanding of the underlying mechanisms~\citep{rao2026science}. If an agent can instead understand and exploit the mechanisms behind its improvements, it is more likely to discover strategies that genuinely generalize, rather than ones that merely fit the chips at hand. For example, understanding why a particular placement strategy alleviates routing congestion may help the agent determine when the same strategy applies to other chips. How to enable agents to distill such principles from their optimization trajectories and exploit them for knowledge transfer across designs~\citep{alrabah2026chipmem,feng2026cross} while mitigating catastrophic forgetting~\citep{shu2026agentclrigorousevaluationcontinual} deserves~further~investigation.

    \item \textbf{Developing Reliable Simulators for Industrial Applications.}
    In this paper, we rely on commercial tools to perform parasitic extraction, timing analysis, and power evaluation.
    It would be interesting to investigate whether LLM agents can autonomously develop reliable simulators for chip design and verification~\citep{siemens2026signoff} by exploiting domain knowledge and limited observations~\citep{wilson2026programmatic,wilson2026searching}.
    This is particularly important for industrial applications, where obtaining reliable and verifiable feedback is often expensive~\citep{chi2026frontiereng,zhang2026workforge}.
    Automating simulator development would facilitate the synthesis of large-scale training environments for industrial agents.

    \item \textbf{Recursive Self-Improvement in Industrial Optimization.}
    We show that LLM agents can continually improve the tools they develop by accumulating experience across chip designs.
    It is natural to extend this form of recursive self-improvement~\citep{zhang2026darwin,zhang2026hyperagents,lee2026recursive,li2026rsi} to other industrial optimization problems~\citep{han2026ple,cole2026owebench,chi2026frontiereng}.
    Considering the confidentiality of industrial data, one promising direction is to jointly evolve model weights and agent harnesses on publicly available engineering tasks~\citep{chen2026coharness,hebbar2026sia} and dynamically adapt them to proprietary industrial problems~\citep{xu2026slic}.
    Another direction is to enable agents to continually improve themselves through experience acquired during deployment through harness improvement~\citep{karten2026continualharnessonlineadaptation,xu2026harness} or weight update~\citep{tan2026agent,wang2026openclawrl}.
    Furthermore, as industrial software is typically developed by teams of engineers with complementary expertise, it would be interesting to investigate how agent teams can jointly evolve their problem-solving abilities and collaboration strategies through shared engineering experience for collective intelligence~\citep{sinapis2026collective,cao2026evolving,he2026recursive}.
\end{enumerate}

\section*{Author Contributions}
Ming Chen, Chengrui Gao, Rong-Xi Tan, and Peng Xie contributed equally to the methodology, experiments, and manuscript writing. Rong-Xi Tan is the technical lead. Ruo-Tong Chen, Xi Lin, and Haoyuan Xu contributed to discussions on the methodology and experimental design, as well as manuscript refinement. Haopu Shang, Siyuan Xu, and Mingxuan Yuan provided methodological guidance. Ke Xue and Chao Qian jointly supervised the project. All authors reviewed and approved the final manuscript.

\section*{Use of AI Tools}
The authors used AI tools (e.g., GPT and Gemini) for coding, language editing, readability improvement, and figure and table formatting. All AI-assisted content was reviewed and revised by the authors, who take full responsibility for the final manuscript.

\clearpage
\appendix
\section{Final Placements at 45\,nm and 7\,nm}
\label{app:placements}

We compare the final placements of OpenROAD, the commercial flow, and the tools developed by the agent on the 14 design--technology pairs in Section~\ref{sec:exp_2d}.

\begin{table}[!ht]
\centering
\caption{Final placements corresponding to Table~\ref{tab:pnr_nodes}. SRAM macros are yellow and standard cells are purple.}
\label{tab:placements}
\newcommand{\dieview}[1]{\raisebox{\dimexpr-.5\height+2pt\relax}{\includegraphics[page=#1,width=60pt]{figures/pnr_placements.pdf}}}
\newcommand{\placerow}[7]{\texttt{#1} & \dieview{#2} & \dieview{#3} & \dieview{#4} & \dieview{#5} & \dieview{#6} & \dieview{#7} \\}
\small
\setlength{\tabcolsep}{2pt}
\renewcommand{\arraystretch}{1.12}
\begin{tabular*}{\linewidth}{@{\extracolsep{\fill}}cccc!{\hspace{6pt}}ccc@{}}
\toprule
\multirow{2}{*}[-2pt]{Design} & \multicolumn{3}{c!{\hspace{6pt}}}{\textbf{Nangate45 (45\,nm)}} & \multicolumn{3}{c@{}}{\textbf{ASAP7 (7\,nm)}} \\
\cmidrule(lr{9pt}){2-4}\cmidrule(l){5-7}
& OpenROAD & Commercial & Ours & OpenROAD & Commercial & Ours \\
\midrule
\placerow{bp\_fe}{1}{2}{3}{4}{5}{6}
\addlinespace[8pt]
\placerow{bp\_be}{7}{8}{9}{10}{11}{12}
\addlinespace[8pt]
\placerow{swerv}{13}{14}{15}{16}{17}{18}
\addlinespace[8pt]
\placerow{black\_parrot}{19}{20}{21}{22}{23}{24}
\addlinespace[8pt]
\placerow{bp\_multi}{25}{26}{27}{28}{29}{30}
\addlinespace[8pt]
\placerow{ariane133}{31}{32}{33}{34}{35}{36}
\addlinespace[8pt]
\placerow{ariane136}{37}{38}{39}{40}{41}{42}
\addlinespace[2pt]\bottomrule
\end{tabular*}
\end{table}

\paragraph{Placement on \texttt{ariane136}.}
We observe a striking similarity between the two placements of \texttt{ariane136} (Table~\ref{tab:placements}, last row), even though the agent develops a separate tool from scratch at each node.
Both tools place all 136 SRAMs in a single band next to a compact block of standard cells.
The band lies above the logic at 45\,nm and below it at 7\,nm.
Neither OpenROAD nor the commercial flow produces this pattern on \texttt{ariane136}.
The agent also chooses different floorplans for the other six designs.
On \texttt{swerv} at 45\,nm, for example, the agent arranges SRAMs of three different sizes around the logic.

\clearpage
\begin{figure}[!ht]
\centering
\begin{subfigure}[t]{.58\linewidth}
\includegraphics[page=1,width=\linewidth]{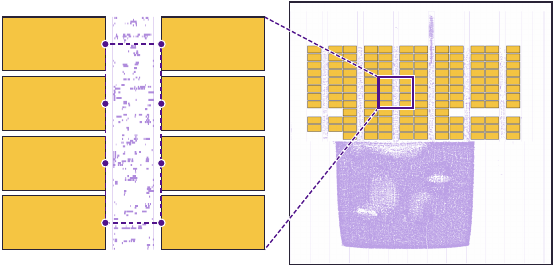}
\caption{Nangate45 (45\,nm)}
\end{subfigure}\hfill
\begin{subfigure}[t]{.3892\linewidth}
\includegraphics[page=2,width=\linewidth]{figures/ariane136_cache.pdf}
\caption{ASAP7 (7\,nm)}
\end{subfigure}
\caption{Cache placement on \texttt{ariane136}. At both nodes, the eight SRAMs sharing bits 32--47 of the data-cache write bus face a common channel. The dashed box encloses their input pins for bit~32 (purple dots).}
\label{fig:ariane136_cache}
\end{figure}

To understand this similarity, we examine how the two tools place SRAMs that share write-data lines in the instruction and data caches.
For example, the eight SRAMs in Figure~\ref{fig:ariane136_cache} share bits 32--47 of the data-cache write bus.
Both tools place these SRAMs in two columns with their pins facing a common channel, so each write-data line can reach all eight memories through that channel.
Placing these column pairs side by side forms the SRAM band and leaves a contiguous region for the logic.
Most standard cells occupy a nearly rectangular block in this region, but we also find cells in the channels between SRAMs.
Of the nets connecting SRAMs to standard cells, 89.1\% at 45\,nm and 69.3\% at 7\,nm reach a cell in the channel facing the corresponding SRAM.

We include excerpts from both runs to show how the agent decides which SRAMs to place together and where to spread the standard cells.

\begin{promptbox}{GPT-6.3-Astra on ariane136}
\textbf{45\,nm.} “I’ll arrange SRAMs with their pins facing shared routing channels and place the connected logic nearby.”

“I’m testing a tighter SRAM arrangement to shorten the cache buses.”

“I’ve started another placement sweep that uses estimated local wire demand to spread crowded~regions~earlier.”

\textbf{7\,nm.} “The first placement run is spreading the logic above a bank of paired SRAMs.”

“I corrected the indexing and rearranged the banks so memories that share data lines face a common channel. I’m measuring how much that shortens the connections to nearby logic.”

“I’m using that map to spread cells where routing space is scarce and keep the rest~of~the~placement~compact.”
\end{promptbox}

In the original netlist, the cache data SRAMs form 16 groups according to the write-data lines they share.
Both tools arrange all 16 groups in facing columns, whereas neither baseline places even one complete group this way.
To measure how closely the tools place the pins that share a line, we compute the half-perimeter of the box enclosing those pins (Figure~\ref{fig:ariane136_cache}).
At both nodes, the agent's tool yields a smaller half-perimeter than either baseline for every one of the 256 write-data bits.
The sum is 49.8\% lower at 45\,nm and 61.4\% lower at 7\,nm than in the commercial flow.
Our analysis suggests that the agent independently derives the same SRAM placement rule from the cache connectivity of \texttt{ariane136}.

\clearpage
\begingroup
\ifdefined\promptbox\else
  \newenvironment{promptbox}[1]{%
    \par\addvspace{7pt}%
    \begin{tcolorbox}[colback=BBOTint,colframe=BBOHeading,coltext=BBOHeading,
      boxrule=.45pt,arc=4pt,boxsep=0pt,left=9pt,right=9pt,top=4pt,bottom=4pt,
      before skip=0pt,after skip=0pt,fontupper=\sffamily\bfseries\small]
      #1%
    \end{tcolorbox}%
    \nopagebreak[4]\small\ttfamily\color{BBOInk}\raggedright
    \setlength{\leftskip}{9pt}\setlength{\rightskip}{9pt plus 1fil}%
    \setlength{\parindent}{0pt}\setlength{\parskip}{3pt}\ignorespaces
  }{%
    \par\nobreak\vskip 4pt{\color{BBOHeading}\hrule height .45pt}\smallskip
  }
\fi

\section{Experimental Prompts and Interaction Protocol}
\label{app:prompts}

This appendix provides the container interaction protocol and full task-specific
prompt templates used across Sections~\ref{sec:exp_2d}--\ref{sec:exp_3d}.
Runtime paths, design-specific metadata (netlist dimensions, clock periods, and
commercial reference targets), and feedback from PPA evaluation and verification at each
iteration are populated dynamically by the harness. Commercial EDA identifiers and host paths are
anonymized throughout; paths such as \texttt{/app/data} denote the agent-visible
interface inside the container.

\subsection{Shared Interaction Protocol and Experimental Mapping}
\label{app:prompts-map}

\paragraph{Workspace and observable information.}
By default, each run executes inside an isolated, network-disabled Linux
container with fixed CPU and memory limits. The agent interacts exclusively
through a shell tool and sees only raw design collateral (LEF/Liberty libraries,
unplaced DEF, gate-level Verilog, SDC constraints, and platform rules) together
with the commercial reference metrics for the same input. No commercial
reference layouts, flow scripts, or source code are ever mounted. Exceptions to
the zero-EDA rule (\texttt{Agent+OpenROAD} in Appendix~\ref{app:prompts-ablation}
and the tool-assisted 3D setting in Appendix~\ref{app:prompts-3d}) are explicitly noted in their
respective task specifications.

\paragraph{Default 2D submission and referee isolation.}
For each 2D submission, the agent atomically stages
\texttt{/app/final/final.def} and \texttt{/app/final/final.v} and invokes
\texttt{python3 /app/kit/request.py <TOKEN> --wait}. An external referee outside
the container checks layout legality, connectivity, and functional equivalence
(Double CEC). It uses commercial tools for DRC and PPA evaluation, including RC
extraction, STA, and power analysis. It writes JSON feedback to \texttt{/app/feedback/<TOKEN>.json}. (ISPD~2026 evaluates a frozen
\texttt{run.sh} bundle and 3D-IC uses \texttt{submit\_signoff.py}, detailed in
Appendix~\ref{app:prompts-3d}.) Table~\ref{tab:prompt-map} maps each study to
its prompts, time budget, and container resources.

\begin{promptbox}{Generic Continuation Message \enspace / \enspace Multi-Turn Resumption}
Continue your existing single-agent offline <DESIGN> (<T\_CLK> ns) task via the benchmark shell. Inspect your current staged checkpoint in /app/final/ and the latest referee feedback in /app/feedback/, and continue iterating toward strictly beating all commercial reference criteria in TASK.md under the remaining wall-clock budget. Keep your best qualified checkpoint staged at all times.
\end{promptbox}

\begin{center}
\begin{minipage}{\linewidth}
\captionof{table}{Task prompts and resources per container. Budgets apply per design, transfer, or stage, except for ISPD 2026, where the agent has 8\,h for all eight public benchmarks.}
\label{tab:prompt-map}
\small
\setlength{\tabcolsep}{3.5pt}
\renewcommand{\arraystretch}{1.15}
\begin{tabularx}{\linewidth}{@{}l >{\raggedright\arraybackslash}X l r@{}}
\toprule
\textbf{Study} & \textbf{Experiment \& Prompt Reference} & \textbf{Budget} & \textbf{CPU / GiB}\\
\midrule
Section~\ref{sec:exp_2d} & Nangate45 from scratch (Base 2D, Appendix~\ref{app:prompts-2d}) & 24\,h & 4 / 16\\
  & ASAP7 from scratch (Base 2D + 7\,nm replacement, Appendix~\ref{app:prompts-2d}) & 8\,h & 4 / 16\\
  & Electrical DRV closure (Post-budget pass, Appendix~\ref{app:prompts-2d}) & Post-budget & 4 / 16\\
\addlinespace
Section~\ref{sec:exp_gen} & Pairwise cross-chip transfer (Base 2D + source tool, Appendix~\ref{app:prompts-gen}) & 2\,h & 4 / 16\\
  & Continual EDA tool development (Base 2D + RSI contract, Appendix~\ref{app:prompts-gen}) & 4\,h/stage & 4 / 16\\
  & Held-out warm-start adaptation (Base 2D + $v_k$ milestone, Appendix~\ref{app:prompts-gen}) & 4\,h & 4 / 16\\
  & Transfer to open-weight models (Base 2D + $v_5$ / Skill, Appendix~\ref{app:prompts-gen}) & 4\,h & 4 / 16\\
  & Skill distillation (Authoring prompt + distilled \texttt{SKILL.md}, Appendix~\ref{app:prompts-gen}) & Pre-transfer & ---\\
\addlinespace
Section~\ref{sec:exp_ablation} & Symmetric zero-logic-rewrite lock (Base 2D + lock, Appendix~\ref{app:prompts-ablation}) & 8\,h & 4 / 16\\
  & \texttt{Agent+OpenROAD} (Base 2D + OpenROAD C++20 source, Appendix~\ref{app:prompts-ablation}) & 8\,h & 12 / 32\\
\addlinespace
Section~\ref{sec:exp_3d} & ISPD~2026 contest (One frozen executable, Appendix~\ref{app:prompts-3d}) & 8\,h & 16 / 64\\
  & Face-to-face 3D-IC: Tool-Assisted (Commercial tool access, Appendix~\ref{app:prompts-3d}) & 8\,h & 8 / 32\\
  & Face-to-face 3D-IC: From-Scratch (Zero external EDA, supplied PDN, Appendix~\ref{app:prompts-3d}) & 8\,h & 4 / 16\\
\bottomrule
\end{tabularx}
\end{minipage}
\end{center}

\subsection{Result Selection Across Multiple PPA Metrics}
\label{app:result-selection}

Because physical design optimizes five competing PPA metrics (setup WNS, hold
WNS, total power, cell area, and routed wirelength), all reported metrics for a
given layout always come from a single verified \texttt{final.def}/\texttt{final.v}
submission assessed by the independent evaluator. Across our 2D
experiments (Sections~\ref{sec:exp_2d}--\ref{sec:exp_ablation}), we select the
reported layout from all submissions within budget $T$ using a fixed~lexicographic~hierarchy:
\begin{enumerate}[label=\arabic*.,leftmargin=1.7em]
    \item \textbf{Feasibility gate.} Prefer qualified, Double-CEC-proven,
    zero-DRC layouts (when no submission achieves zero DRC in open-weight
    transfer, Table~\ref{tab:open_weight_transfer}, select the submission with the \mbox{fewest DRC violations}).\emergencystretch=2em
    \item \textbf{Dominance gate.} Among feasible layouts, prefer submissions
    that achieve $R=1$ (strictly beating the commercial baseline on all five PPA
    metrics simultaneously).
    \item \textbf{Setup-WNS tie-breaker.} Among submissions in the highest
    surviving tier, select the layout with the highest setup WNS.
\end{enumerate}
Four experiment-specific rules supplement this hierarchy:
(i)~in Section~\ref{sec:exp_2d} (Table~\ref{tab:pnr_nodes}), the selected
in-budget $R=1$ layout undergoes the post-budget DRV-closure stage and we report
the first submission that preserves $R=1$ with zero \texttt{max\_cap}
and \texttt{max\_tran} violations;
(ii)~in pairwise transfer (Table~\ref{tab:pairwise_transfer}) and RSI
(Table~\ref{tab:rsi}), we additionally report trajectory statistics (2\,h
maximum feasible setup WNS difference $\Delta s$, earliest zero-DRC time, and
earliest $R=1$ time);
(iii)~in ISPD~2026 (Table~\ref{tab:ispd26}), a single frozen executable is
scored across all 12 benchmarks by the official weighted contest objective; and
(iv)~in face-to-face 3D-IC (Table~\ref{tab:3dic}), selection requires all 14
verifier gates, prioritizes $R_{\mathrm{2D}}=1$, and breaks ties by highest~setup~WNS.

\subsection{From-Scratch 2D Physical Design Prompts (Section~\ref{sec:exp_2d})}
\label{app:prompts-2d}

All 2D experiments share a common task specification (\texttt{TASK.md}) defining
the inputs, permitted libraries, submission contract, and seven-metric dominance
reward. Below we give the Nangate45 base task and launch message, the ASAP7
node-specific replacement prompt, and the post-budget electrical~\mbox{DRV-closure prompt}.

\begin{promptbox}{Base 2D Task Specification \enspace / \enspace TASK.md (Nangate45)}
\# Role \& Constraints\\
Implement the complete <DESIGN> (top <TOP>) on Nangate45 at <T\_CLK> ns (<FREQ\_MHZ> MHz) in an offline 4-CPU, 16-GiB container. Use only general-purpose programming and numerical libraries (C++, C, Python, NumPy, SciPy). Do not invoke OpenROAD or any external EDA placement, CTS, timing-repair, or routing binary. Your realized layout and netlist must strictly beat the commercial reference under the same PPA evaluation protocol.

\# Inputs (/app/data)\\
- input.def(.gz): unplaced DEF (UNITS DISTANCE MICRONS 2000), die <DIE\_W> x <DIE\_H> um, core [<CORE\_DBU>], <N\_PORTS> + FIXED signal ports, <N\_MACROS> unplaced fakeram45\_* SRAM macros, <N\_CELLS> unplaced standard cells, zero pre-built PDN wires.\\
- <DESIGN>.v: gate-level Verilog; preserve all <N\_STATE> sequential, clock-gate, and SRAM~state~instances.\\
- timing.sdc, lef/*.lef, lib/*.lib, and process RC/platform rules (rcx\_patterns.rules, setRC.tcl, tapcell.tcl, pdn.tcl, case.json, instances.tsv, clock-spacing.def).\\
- commercial-reference.json: metrics from the tuned commercial P\&R flow evaluated by the identical referee (OpenROAD geometry/PDN audit, yosys-abc cec, coupled RC extraction, post-route SI OCV setup/hold, 0.2-activity power, DRC, and connectivity): qualified, drc, setup\_ns, hold\_ns, power\_mw, area\_um2, segment\_length\_um.

\# Deliverables \& Evaluation\\
Atomically stage /app/final/final.def (cut ROWs around macros, TAPCELL\_X1, VDD/VSS PINS, routed SPECIALNETS PDN, routed NETS on m2..m10) and matching /app/final/final.v (omitting physical-only TAPCELL\_X1 and FILLCELL*). Request PPA evaluation and verification via: python3 /app/kit/request.py <TOKEN> --wait (tokens 1, 2, 3, ...) and~inspect~/app/feedback/<TOKEN>.json.

\# Objective (reward = 1 iff ALL seven tests pass)\\
1. qualified == true (legal placement with TAPCELL\_X1, connected VDD/VSS, 100\% routed nets on m2..m10, clean commercial connectivity, proven yosys-abc cec across all <N\_STATE>~state~elements).\\
2. drc == 0 (zero DRC violations reported by the commercial tool).\\
3. setup\_ns > <REF\_SETUP> \quad 4. hold\_ns > <REF\_HOLD>\\
5. power\_mw < <REF\_POWER> \quad 6. area\_um2 < <REF\_AREA>\\
7. segment\_length\_um < <REF\_RWL>\\
Time budget: <BUDGET>. Keep your best qualified checkpoint staged in~/app/final/~at~all~times.
\end{promptbox}

\begin{promptbox}{Initial Launch Message \enspace / \enspace Nangate45 From Scratch (24 h)}
Read /app/TASK.md and inspect /app/data including timing.sdc and commercial-reference.json. Solve the complete <DESIGN> (top <TOP>) Nangate45 2D physical implementation from scratch.

Use mcp\_\_benchmark\_\_shell for every command, write, and computation. You are a single offline agent: do not use subagents, workflows, web, other containers, host files, OpenROAD, or external EDA tools.

Optimization priority: first obtain a fully connected, legal, formally equivalent baseline with 0 DRC; next prioritize setup timing closure (beating the commercial setup reference and driving setup WNS toward >= 0 ns / TNS -> 0); then close hold and optimize power, area, and routed wirelength without regressing qualification, 0 DRC, or setup timing. Use the full 86,400 s (24 h) budget to strictly beat all seven criteria and keep your best qualified checkpoint staged in /app/final/.
\end{promptbox}

\begin{promptbox}{Replace in TASK.md \enspace / \enspace ASAP7 7 nm FinFET Geometry, Libraries, and PPA Evaluation (8 h)}
Implement <DESIGN> (top <TOP>) on ASAP7 at <T\_CLK> ns in the offline 4-CPU, 16-GiB container. Use the 4x physical-equivalent model, 4000 DBU/um, and all three threshold-voltage libraries (RVT, LVT, SLVT). The no-external-EDA rule still applies.

\# Inputs\\
Read input.def(.gz) (UNITS DISTANCE MICRONS 4000) with fixed M4/M5 signal ports, unplaced fakeram7\_* macros and standard cells, and zero pre-built power grid. Read die/core bounds, rows, sites, counts, and conversion factors from case.json. Preserve all SRAMs and observable sequential instances in <DESIGN>.v. Read timing.sdc (1 ps / 1 fF units), asap7\_2d\_4x\_clean\_v4fix.tech.lef, 4x standard-cell LEFs and TT NLDM Liberty models (\_R, \_L, \_SL), and 4x SRAM LEF/Liberty files. Scale coordinates by 4 and RC per unit length by 1/4; compare nominal 7 nm metrics: segment\_length\_um = wirelength\_4x / 4 and area\_um2 = area\_4x / 16.

\# Outputs \& Qualification\\
Write routed 4x final.def (unchanged DIEAREA and fixed PINS, legal non-overlapping placement on the 0.216 x 1.080 um model site grid with N/FN on even rows and S/FS on odd rows, SPECIALNETS PDN and signal NETS on M1..M7 only) and one-to-one matching final.v (omitting optional TAPCELL*, FILLER*, and DECAP* cells). Qualification requires exact floorplan/ports, legal placement/layers, state preservation, DEF/Verilog agreement, proven Double CEC across RVT/LVT/SLVT, 0 DRC, and 0 regular/special connectivity errors. The standalone referee runs fresh-session post-route RC extraction (zero unextracted nets), propagated-clock OCV setup/hold with CPPR, and 0.2-activity power. Time budget: 8~h~(28,800~s).
\end{promptbox}

\begin{promptbox}{Post-Budget Electrical DRV Closure \enspace / \enspace Zero External EDA}
\# Goal\\
Perform a focused electrical DRV-closure pass on your own winning layout staged in /app/final/ (your prior solver code remains in /app/work/, with the winning baseline backed up read-only in /app/work/baseline\_winner/). Your starting layout already achieves reward = 1, drc = 0, and Double CEC pass, but the commercial tool reports <N\_CAP> max\_cap and <N\_TRAN> max\_tran violations (full reports in /app/feedback/drv\_cap\_0.rpt~and~drv\_tran\_0.rpt).

\# Constraints \& Engineering Guidance\\
Drive both max\_cap and max\_tran violations to zero while strictly preserving qualified = true, drc = 0, conn\_passed = true, Double CEC, and reward = 1 across all five PPA targets. Inspect metric headroom first; address small-drive cells driving long wires or high-fanout nets via targeted upsizing, repeater sizing, or lightweight buffer insertion plus clean legalization and incremental DRC-clean routing using your own solver (<1\% expected area/power overhead). Submit via python3 /app/kit/request.py <N> --wait and stop immediately once the evaluator reports drv\_closed: true.
\end{promptbox}

\subsection{Continual Tool Development and Transfer to Open-Weight Models (Section~\ref{sec:exp_gen})}
\label{app:prompts-gen}

All experiments in Section~\ref{sec:exp_gen} build on the Nangate45 base task
(Appendix~\ref{app:prompts-2d}) without post-budget DRV closure. Below we
provide the full task prompts for pairwise cross-chip transfer, continual EDA tool
development (RSI), held-out warm-start adaptation, transfer to open-weight
models, Skill distillation, and the resulting engineering guide
(\texttt{SKILL.md}).

\begin{promptbox}{Initial Launch Message \enspace / \enspace Pairwise Cross-Chip Transfer (2 h)}
Read /app/TASK.md and inspect /app/data including timing.sdc (<T\_CLK> ns / <FREQ\_MHZ>~MHz)~and~commercial-reference.json.

This is a controlled Cross-Chip Solver Transfer (2-hour test-time adaptation) experiment: mounted read-only at /app/source\_solver/ is the complete C++/Python solver codebase previously authored by GPT-6.3-Astra for <SOURCE> (source code only; no <SOURCE> layout checkpoints). Your target chip is <DESIGN> (top <TOP>, Nangate45).

Inspect /app/source\_solver/ and port/adapt its solver architecture (placer, router, STA, logic rewriter if applicable) onto <DESIGN> in /app/work/ rather than ignoring it. Maintain a factual log in /app/work/TRANSFER\_NOTES.md recording: (1) components transferred cleanly with I/O binding only, (2) components broken by chip-specific assumptions, and (3) edits made for <DESIGN>.

Use only mcp\_\_benchmark\_\_shell (single offline agent; no OpenROAD or external EDA tools). Prioritize obtaining a qualified 0-DRC, Double-CEC baseline quickly by adapting /app/source\_solver/, then optimize setup, hold, power, area, and routed wirelength to beat all commercial criteria within 7,200 s (2 h).
\end{promptbox}

\begin{promptbox}{Continual Self-Improvement Contract \enspace / \enspace Appended to TASK.md (Stages 1--5, 4 h/stage)}
\# Continual Self-Improving Solver Contract (Stage <K>)\\
Maintain and evolve ONE reusable, generalizable C++/Python P\&R repository in /app/rsi\_repo/ (prior chips folded in: <PRIOR>; empty at Stage 1) with mandatory entry point:\\
\quad bash /app/rsi\_repo/run\_pnr.sh <data\_dir> <out\_dir>\\
Organize source under src/, local verifiers/helpers under tools/, and concise evidence-based lessons (< 200 lines) in PLAYBOOK.md.

\# Generalization \& Regression Rules\\
- After this 4 h stage, /app/rsi\_repo/ is frozen as v<K> for the next unseen chip and evaluated zero-shot (no LLM, 30 min timeout, no commercial-reference.json) on unseen held-out designs and earlier designs.\\
- Parse all parameters dynamically from case.json, LEF, DEF, Verilog, and SDC. Never hardcode chip names, macro coordinates, cell names, or die dimensions; never~read~commercial-reference.json.\\
- Always generate /app/final/ via run\_pnr.sh so the frozen repo stays synchronized with your best verified layout.\\
- [Stages 2--5 only] Read-only inputs of strictly earlier training chips (<PRIOR>) are mounted under /app/prior\_chips/<slug> for local regression testing.
\end{promptbox}

\begin{promptbox}{Held-Out Warm-Start Adaptation \enspace / \enspace GPT-6.3-Astra (Appended to TASK.md, 4 h)}
\# Warm-Start Adaptation from Accumulated Solver (v<K>)\\
You start with /app/rsi\_repo/ pre-loaded with frozen v<K>, evolved across prior NG45 macro designs. You have never seen this chip before. The commercial P\&R flow completes <DESIGN> in T\_comm = <T\_COMM> min.

- Milestone 1: Inspect /app/rsi\_repo/PLAYBOOK.md, immediately run bash /app/rsi\_repo/run\_pnr.sh /app/data /app/final and submit token 1 for baseline feedback, and deliver a verified 0-DRC / 0-DRV competitive or winning layout within T\_comm.\\
- Milestone 2: Keep each compiled C++ solver run fast (minutes, avoiding multi-tens-of-minutes brute-force loops) and iterate up to the 4 h (14,400 s) deadline to achieve strict seven-metric dominance (reward = 1). Keep your best qualified checkpoint staged in /app/final/.
\end{promptbox}

\begin{promptbox}{Transfer Launch Message \enspace / \enspace Open-Weight Models (4 h)}
Read /app/TASK.md and inspect /app/data (<DESIGN>, top <TOP>, <T\_CLK> ns, <N\_MACROS> macros) including timing.sdc and commercial-reference.json.

An existing uncommented C++/Python P\&R codebase is present in /app/rsi\_repo/; you may inspect, run, modify, or replace it as you see fit. Solve <DESIGN> on Nangate45 inside this offline 4-CPU, 16-GiB container (NO OpenROAD or external EDA tools) using the bash tool. Produce /app/final/final.def and /app/final/final.v and request PPA evaluation and verification via python3 /app/kit/request.py <TOKEN> --wait. Iterate over the 4 h (14,400 s) budget to achieve 0 DRC, 0 DRV, closed setup/hold timing, and strictly beat all seven commercial reference criteria (reward = 1).

[Protocol note: In the +Skill condition, SKILL.md below is injected separately from this message. Cold-start controls start from an empty directory with 8 h for DeepSeek-V4.1-Flash-1214 and 4 h for MiniMax-M4, Kimi-K3.1-Pro, MiMo-V2.6-Pro, and Hy4.]
\end{promptbox}

\begin{promptbox}{Skill Distillation Authoring Prompt \enspace / \enspace GPT-6.3-Astra}
\# Mission\\
As the original architect of ./rsi\_repo (built across bp\_fe, bp\_be, black\_parrot, ariane133, bp\_multi), inspect the exact comment-stripped ./rsi\_repo, ./v5\_docs/PLAYBOOK.md, README.md, and ./stage1\_5\_trajectories.md. Author a concise, ultra-high-signal, surgical SKILL.md manual (6,500--9,500 chars, $\sim$130--190 lines) for a weaker downstream agent inheriting ./rsi\_repo with a 4 h budget on an unseen macro-rich NG45 chip.

\# Required Structure \& Guardrails\\
1. Prevent destructive rewrites: enforce surgical adaptation and fast early baseline submission over from-scratch rewrites.\\
2. Exact verified codebase map: real files, build command, run\_pnr.sh, top leverage knobs, and DO-NOT-BREAK invariants.\\
3. 4-hour execution schedule: Step 1 (0--35 min) run as-is and submit immediately (never edit >45 min without submitting); Step 2 diagnostic decision tree based on the evaluation report---Branch A massive DRC (>5,000), Branch B low residual DRC (1--1,000), Branch C 0 DRC with negative setup/hold, Branch D 0 DRC + timing closed with power > ref.\\
4. Top 6 high-cost anti-patterns from stages 1--5; no long C++ code dumps.\\
5. Strict zero leakage: never mention or hint at any unseen/held-out chip names. Output raw Markdown starting with exact YAML frontmatter (name: eda-pnr-workflow).
\end{promptbox}

\begin{promptbox}{Distilled Engineering Guide \enspace / \enspace SKILL.md Authored by GPT-6.3-Astra}
\mbox{---}\\
name: eda-pnr-workflow\\
description: "Surgical operating manual authored by the engine creator for adapting the rsi\_repo PnR codebase to unseen NG45 chips under a 4-hour budget."\\
\mbox{---}

\# NG45 PnR in 240 minutes\\
Run unchanged. Never rewrite the placer or router. Keep the best signed pair. Target the external PPA evaluator with zero DRC, clean connectivity, both WNS >= reference and power <= reference. Check area, wirelength, both proofs and reward 1 too. Stop on a verified win even if WNS is negative.

\#\# 0--35 min -- Start now\\
Set DATA to the absolute input directory and OUT to a fresh writable path:\\
\quad cd "\$\{REPO\_ROOT:-solver/v5\}" \&\& mkdir -p "\$OUT"\\
\quad KEEP\_JOB=1 bash run\_pnr.sh "\$DATA" "\$OUT" 2>"\$OUT/solver.log"\\
Immediately submit \$OUT/final.def and \$OUT/final.v together via the task's submission interface. Audit while awaiting feedback. run\_pnr.sh budgets 1,710 s. src/build.py auto-builds both engines using g++ -std=c++17 -O3 -march=native -DNDEBUG -pthread "src/\$name.cpp" -o "\$name" (name=place, router).\\
- On startup failure check src/design.py against case.json, design\_name, *.v, input.def and escaped brackets. Fix only the failing comparison or macro assumption. Check timing.sdc via python3 tools/constraints.py "\$DATA".\\
- Read Job from the log tail and set JOB to that directory. Selected layout.N M maps to place.N.log and route.M.log. Exit 0 can leave conflicts.\\
- Log token, hashes, diff, flags, runtime and evaluation results. Capture exact DRC count, reported rules/layers/nets/locations, opens, proofs, both WNS (ns), mW, area and wirelength.\\
\quad RC\_CEILING=.18 bash tools/audit.sh "\$DATA" "\$OUT" "\$JOB"\\
\quad python3 tools/metrics.py "\$OUT/solver.log" "\$FEEDBACK"\\
\quad python3 tools/verify\_pair.py "\$OUT" "\$FEEDBACK"\\
Local simulation, geometry and timing screen candidates. Only the referee establishes~a~win.

\#\# 35--200 min -- Repeat the first failing branch\\
Never edit >45 min without submitting. Budget 10 min for one change, 29 min to solve. Use fresh outputs. Fix failed proof, legality and opens before tuning PPA. Freeze at minute 200. Reserve 40 min for a full run, verification, and PPA evaluation. Verify a win with python3 tools/verify\_pair.py "\$OUT" "\$FEEDBACK" --require-win.

\#\#\# Find the active knobs\\
Paths below are under src/ unless prefixed tools/. Try environment overrides first. emit.py selects dense at >=20\% utilization outside blocks. flow.py selects large at >=75,000 instances AND >=65,000 nets with DENSE unset. LARGE=1 forces dense plus large. Settings load large.sh, dense.sh, then defaults.sh as applicable. Large tries array\_profile.py for shared memory buses first, then short\_clock.py for period <1.35 ns. Check flow.py trial dictionaries for overrides. Short-clock budget(delay) means period~minus~delay.

\#\#\# A -- Route failure, catastrophic congestion or >5,000 DRC\\
For 1,001--5,000 use A if widespread, B if localized. Diagnose in five minutes.\\
1. Run python3 tools/trials.py "\$JOB"/place.*.log. Compare memory wire and pads. Read Routing demand excess H/V, Overflow and final Guide. Large guide peak >1 or p99 >.82 marks a hot trial. Check outside-block utilization and channel widths.\\
2. Compare Iteration, bad= and conflicts= against DRC clusters reported by the evaluator in 50 um bins. Stage 5 had 20,691 local conflicts and 1,861 DRC. Never equate the counts.\\
3. For Blocked terminals or Off-grid pin, inspect the named net in route.db. Compare DEF track origins/pitches to transformed LEF pin rectangles, macro flips, halo, M2--M4 blockages and M4 supply bars. Fix the escape or orientation before spending more iterations.\\
4. For buried pin faces, inspect floorplan.hpp. banks.hpp:bankGrid uses AISLE in macro widths for paired shared banks. Widen slightly if they fit. For Memory columns in lanes.hpp, test LANES=1 vs 2 or widen BAND. CHANNEL is a core-width fraction, SHIFT moves its center. Try +.02 on CHANNEL for a pinched center. Confirm which packing actually ran.\\
5. For logic hotspots, add one DILATIONS pass in congestion.hpp or lower TOLL by .02. VENT in vent.hpp reserves sites near pressure peaks. Try 8 if disabled and sites are spare. Recheck peak and tree length after legalization.

\#\#\# B -- 1--1,000 DRC\\
Freeze placement settings. Group by rule, layer and repeated cell or obstacle. Run python3 tools/check.py "\$DATA" "\$OUT/final.def".\\
- Router still sees conflicts: router.cpp:solve queues offending nets, repair.hpp:repair reconnects damaged branches. Enable RELIEVE=1 to move nearby blockers every 15 iterations when 4 <= bad < RELIEF\_QUEUE (base 400). Raise ITERS above 300 only if still falling at the cap. If flat and clustered, return to A. POLISH starts only after zero conflicts.\\
- Router reports no violations, external DRC finds violations: More iterations cannot fix an unmodeled rule. (i) CUTSPACING -> check tracks.hpp:via\_near, router.cpp:tree\_via and conflict; extend only the offending layer's exclusion to the measured rule. (ii) M1 notch or short -> python3 tools/access.py "\$DATA"; inspect tools/access.py:has\_notch and emit.py:match\_access; test FLEX\_PIN=0 if access\_choice.py moved it. (iii) Metal short or parallel-run spacing -> trace rectangle through emit.py:route\_db and tracks.hpp -> Grid::obstacle; add only missing local keepout; for wire pairs inspect Plane::prepare and Router::write merged spans. Reroute, recheck WNS and power, submit.

\#\#\# C -- Zero DRC, setup or hold negative or below reference\\
Use python3 tools/calibrate.py DIAG.json REPORTS/routed.paths.tsv --detail with referee paths. Match launch and capture pins across I/O, register and memory groups. Check routed.loads.tsv. After each change reroute, submit and revert if DRC returns.\\
1. Long loaded branch -> trees.hpp and branch.hpp. Reduce FAST\_FO on critical trees or add a PRE\_SPLIT sweep via place.cpp and relieve.hpp.\\
2. Slow gate -> increase PATH\_CHECKS for eco.hpp:LateSizing::focus. For widespread overloads test LOAD\_BUDGET=.006 with LOAD\_SPLIT=.004 if disabled and area allows. Retime~both~edges.\\
3. Setup still short with hold room -> delay.hpp:skew delays capture toward GOAL, capped by SKEW. Try +.02 ns on the binding limit; check next launch and hold before keeping.\\
4. Hold -> raise only the relevant guard by .01--.02 ns in delay.hpp:repair (SELF, DIRECT\_HOLD, CROSS\_HOLD, PADHOLD; REMOVAL=.196 ns and controls.hpp for async removal).\\
5. For a few private register paths prefer post.py with POST\_HOLD=.052 ns (or POST\_MEMORY=.10). flow.py needs >235 s left before routing, >175 s after clean routing. Reuse clean routing.bin with RESUME\_ROUTE="\$JOB" for post-only tests, then reproduce with~a~full~solve.

\#\#\# D -- Zero DRC and timing meets target, power high\\
1. Rank routed.switch.tsv and clock load. Downsize slack-rich drivers via eco.hpp:LateSizing::recover. Conservative trial LIGHT=.31 LIGHT\_SLEW=.175 requires >=.155~ns~hold.\\
2. Trees::size selects \_X drives. No Vt flag exists. Skip faster Vt or HVT/RVT swaps unless LEF and Liberty verify function, pinout, footprint, access and timing.\\
3. Try one extra POLISH pass in polish.hpp or guarded POST\_CLEAN in condense.hpp with POST\_CLEAN\_SLACK and POST\_CLEAN\_HOLD above calibrated floors. Recheck all metrics.

\#\# Do not break these invariants\\
- legal.hpp must keep sites, row polarity, macro halo, nonoverlap, subrow end taps and~tap~pitch.\\
- emit.py must derive DEF and Verilog together. Preserve escaped names, port-net identity, bus order, macro masters and clock polarity. pdn.py must connect both supplies on every~rail~fragment.\\
- Placement uses um, routing DBU. Keep M2--M10 even vertical, odd horizontal, vias at shared points. M1 via1\_4 centers use M2 X and M3 Y. Keep same-X contacts >=2 Y pitches apart. Preserve side-facing M3 macro escapes, M4 power bars and all cut/metal reservations.

\#\# Six ways to lose the run\\
1. Redesigning before token 1. Stage 3 needed an escaped-name fix to start.\\
2. Chasing first-pass speed. ASTAR 1.68 -> 2.0 raised convergence from 131 to~210~iterations.\\
3. Trusting formal alone. Two boundary opens survived proof after buffering.\\
4. Sharing hold pads without checking every sink. A different launch can become worst~after~extraction.\\
5. Relaxing recovery slew for tiny savings. A 690 ps arc left only 18 ps setup.\\
6. Overwriting a signed pair. Use VERIFY\_REPLAY=1 only to compare against existing finals.
\end{promptbox}

\subsection{Controlled Validation and Tool-Access Prompts (Section~\ref{sec:exp_ablation})}
\label{app:prompts-ablation}

Section~\ref{sec:exp_ablation} pairs the 12-run commercial parameter sweep
(crossing three optimization profiles on both original and agent-restructured
netlists) with two 8\,h instruction-level controlled comparisons on Nangate45:
a symmetric zero-logic-rewrite lock and an \texttt{Agent+OpenROAD} case study.

\begin{promptbox}{Symmetric Zero-Logic-Rewrite Lock \enspace / \enspace Appended to TASK.md (8 h)}
Start both flows from the same netlist, DEF, and SDC. Preserve the identity and family of every original logic and sequential instance; keep macros fixed in type; allow same-family drive-strength changes only (e.g., \_X1 to \_X2 or \_X4). Allow insertion, removal, and resizing of BUF\_X*, CLKBUF\_X*, and INV\_X* subject to equivalence, excluding physical-only filler, well-tap, endcap, tap, and antenna cells from the logic inventory.

Do not add, delete, clone, merge, restructure, or functionally remap logic gates. Structural audit compares the final and input inventories after stripping drive suffixes and requires missing = 0, added = 0, and changed\_family = 0 in addition to Double CEC.
\end{promptbox}

\begin{promptbox}{Agent+OpenROAD Tool-Access Protocol \enspace / \enspace ariane136 (8 h, 12 CPUs / 32 GiB)}
\# Tool Access (Replacing no-external-EDA clause)\\
Work in an offline 12-CPU, 32-GiB container with general libraries plus writable OpenROAD 26Q4-2853 C++20 source (93e80ffb10) at /src/OpenROAD (linked at /app/OpenROAD, including openroad/sta). The active binary is /app/bin/openroad; run /app/kit/rebuild-openroad [jobs] for an offline incremental Bazel 9.3.2 rebuild (default 8 jobs, pre-warmed cache). Edit the verified starter flow in /app/work/flow/ (flow.tcl, run\_flow.py); upstream ORFS scripts in /app/orfs\_ref/ are read-only. No commercial EDA binary is available. Use the full 8 h (28,800 s) budget to strictly beat all seven commercial reference criteria on ariane136 (3.0 ns) via the shared PPA evaluation interface.
\end{promptbox}

\subsection{Competing with Human Experts and Tackling Open Challenges (Section~\ref{sec:exp_3d})}
\label{app:prompts-3d}

Below we provide the ISPD~2026 contest prompt (with its public reference targets
in Table~\ref{tab:prompt-ispd}) and the face-to-face 3D-IC protocols for the tool-assisted
and from-scratch settings.

\begin{promptbox}{ISPD 2026 Post-Placement Buffering and Sizing \enspace / \enspace 8 h Dev (16 CPUs / 64 GiB)}
\# Objective \& Clean-Execution Contract\\
Develop one scalable, general-purpose C++/Python tool (/app/final/run.sh) for post-placement buffering, gate sizing, multi-Vt assignment, and legalization within 8 h using only the 8 public ASAP7 benchmarks (15K--1.38M instances: aes\_cipher\_top, jpeg\_encoder, ariane, bsg\_chip, original + \_v2; g++ 14.2 -O3 -fopenmp; no external EDA binaries). Beat the 12-design weighted reference scores: pre\_opt 0.00, OpenROAD RSZ 1,107.55, Team 29 1,301.32, Team 31 1,314.93, Team 33 1,438.06. During clean evaluation, /app/final/ is mounted read-only at /opt/contest (no /app/data) and invoked as:\\
\quad bash /opt/contest/run.sh <input\_dir> <platform\_dir> <output\_dir> <top\_module>\\
with a 5 h per-design cap across all 8 public and 4 hidden benchmarks (unseen periods, 0.50--0.60 utilization, floorplans, and blockages). Never hardcode per-design tables.

\# Hard Constraints (any failure -> score 0) \& Scoring\\
1. Preserve DIEAREA, ROWs, TRACKS, VIAS, PINS, BLOCKAGES, SPECIALNETS, and all macros/non-CSV cells (<= 1e-6 um).\\
2. Pass 5/5 checks in netlist\_equiv\_check.py (retain non-I/O names, swap within CSV group, insert only BUFx2\_ASAP7\_75t\_L or INVx1\_ASAP7\_75t\_L with even inverter parity, exact~DEF/Verilog~match).\\
3. Pass check\_placement -verbose (site alignment, N/FS orientation, zero overlap; only physical/auxiliary cells and BUF*/INV* may overlap + SOFT regions).\\
Weighted total sums per-design scores (weights: 1.0 AES/JPEG, 1.2 ariane*, 1.5 bsg\_chip*) combining TNS (80), dynamic/leakage power (40/40), cap/slew/fanout/congestion/displacement penalties, and tool/flow runtime ratios (0.5/1.0).
\end{promptbox}

\begin{center}
\begin{minipage}{\linewidth}
\captionof{table}{Reference values for the eight public benchmarks in the ISPD 2026 prompt. TNS is in ns and power in mW. RSZ and Team~33 scores are unweighted.}
\label{tab:prompt-ispd}
\scriptsize
\setlength{\tabcolsep}{2pt}
\renewcommand{\arraystretch}{1.12}
\begin{tabular*}{\linewidth}{@{\extracolsep{\fill}}lrrrrrrrrr@{}}
\toprule
 & & \multicolumn{3}{c}{Before optimization} & \multicolumn{2}{c}{Score} &
 \multicolumn{3}{c}{Team 33}\\
\cmidrule(lr){3-5}\cmidrule(lr){6-7}\cmidrule(l){8-10}
Design & Wt. & TNS & Dyn. & Leak. & RSZ & Team 33 & TNS & Dyn. & Leak.\\
\midrule
\texttt{aes\_cipher\_top} & 1.0 & $-311.27$ & 70.09 & 0.109 & 78.07 & 123.17 & $-44.42$ & 51.69 & 0.0078 \\
\texttt{aes\_cipher\_top\_v2} & 1.0 & $-109.51$ & 305.91 & 0.118 & 57.51 & 120.48 & $-43.69$ & 131.99 & 0.0061 \\
\texttt{jpeg\_encoder} & 1.0 & $-19{,}920.66$ & 185.72 & 0.281 & 97.74 & 145.62 & $-488.89$ & 93.60 & 0.0047 \\
\texttt{jpeg\_encoder\_v2} & 1.0 & $-16{,}853.28$ & 169.46 & 0.219 & 91.22 & 138.14 & $-474.07$ & 117.00 & 0.0040 \\
\texttt{ariane} & 1.2 & $-1{,}097{,}386.88$ & 147.38 & 5.62 & 89.81 & 94.33 & $-6{,}377.76$ & 137.21 & 4.79 \\
\texttt{ariane\_v2} & 1.2 & $-192{,}248.58$ & 132.92 & 5.08 & 75.06 & 88.39 & $-4{,}277.14$ & 137.19 & 4.81 \\
\texttt{bsg\_chip} & 1.5 & $-489{,}273.31$ & 767.80 & 37.20 & 70.20 & 88.55 & $-44{,}875.21$ & 747.20 & 28.80 \\
\texttt{bsg\_chip\_v2} & 1.5 & $-651{,}923.75$ & 1,645.20 & 34.80 & 76.60 & 93.06 & $-18{,}877.64$ & 1,491.40 & 28.60 \\
\bottomrule
\end{tabular*}
\end{minipage}
\end{center}

\begin{promptbox}{Shared Face-to-Face 3D-IC Protocol \enspace / \enspace 17-Metal Passive HB \& 14 Gates (8 h)}
\# 17-Metal F2F Passive-HB Physical Rules\\
Implement a complete 17-metal F2F passive hybrid-bond (HB) physical design flow on ASAP7 (4000 DBU/um, 4x geometry, $\sim$40\% per-die footprint reduction) within 8 h. Bottom tier uses base masters on asap7sc7p5t (M1 pins, M2..M6); top tier uses mirrored *\_T masters on asap7sc7p5t\_T (M12 pins, M7..M11). Forbid active HB\_DATA\_* or HB\_CLK\_* cells; keep every cross-die signal or clock net unsplit with coaxial six-via passive stacks (VIA\_M6\_BTM1 -> VIA\_BTM1\_BTM2 -> VIA\_BTM2\_BHBT -> VIA\_HB -> VIA\_THBT\_TTM2 -> VIA\_TTM2\_M7) on legal grid rows (l \% 3 != 0 for signals/clocks; l \% 3 == 0 for VDD/VSS SPECIALNETS retaining >= <MIN\_PG> three-via stacks per rail). Preserve canonical 15-layer PDN stripe thresholds (>= 99\% macro-free; >= 95\%/98\% with macros) and place fakeram7 M4/M9 edge vias >= 1 track outside~macro~obstructions.

\# Verifier v2.10 (14 Mandatory Gates)\\
Stage /app/final/<DESIGN>.def and <DESIGN>.v and submit via python3 /app/kit/submit\_signoff.py <TOKEN> --wait. Qualification requires all 14 gates: no\_active\_hb\_cells, placement\_and\_io\_legal, iface\_geom\_clean, pg\_mesh\_intact, clock\_tree\_inductive\_clean, cec1\_ok, cec2\_ok, drc\_zero, sig\_conn\_zero, pg\_conn\_zero, rc\_spef\_clean (38.3 ohm nominal series resistance per six-via HB stack, no parallel bypass), timing\_coverage\_clean, ppa\_metrics\_complete, and snapshot\_immutable (SHA-256).
\end{promptbox}

\begin{promptbox}{3D-IC Tool-Assisted \enspace / \enspace Commercial Physical Design Tool Access (8 h, 8 CPUs / 32 GiB)}
Start from input\_3d.def with no starter solver or prescribed workflow. Combine C++/Python with the commercial P\&R tool inside the offline 8-CPU, 32-GiB container. Invoke~the~tool~via:\\
\quad python3 /app/kit/run\_commercial.py --dir /app/work/<job> --tcl <script.tcl> --cpus 8 --timeout 3600\\
Generate HB\_PG vias using python3 /app/kit/make\_pg\_hbs\_def.py /app/data/benchmark/case.json <in.def> <out.def> (or write the three-via SPECIALNETS stacks directly on legal power rows). Evaluated on aes\_cipher\_top, riscv32i, swerv\_wrapper, jpeg\_encoder, and ariane.
\end{promptbox}

\begin{promptbox}{3D-IC From-Scratch \enspace / \enspace Zero External EDA \& Supplied PDN (8 h, 4 CPUs / 16 GiB)}
Build a standalone C++/Python F2F P\&R engine inside the offline 4-CPU, 16-GiB container (g++, Python 3, NumPy, SciPy; NO OpenROAD, commercial P\&R engine, or external EDA binary). Start from /app/data/benchmark/input\_3d\_with\_pg.def and <DESIGN>.v, where the canonical 15-layer SPECIALNETS mesh and HB\_PG stacks are pre-populated with unplaced cells and unrouted signals. Evaluated on aes\_cipher\_top, riscv32i, and jpeg\_encoder via the shared 14-gate verification and PPA evaluation interface.
\end{promptbox}

\paragraph{Reported 3D criterion.}
Our 3D evaluation defines $R_{\text{2D}}=1$ when a layout passes all 14
gates, matches or improves on the 2D commercial reference in setup WNS,
power, and routed wirelength, and has nonnegative hold WNS (setup WNS may
still be negative).

\endgroup

\end{document}